%% file: main_report.tex
\documentclass[preprint,12pt,authoryear]{elsarticle}
\usepackage{amsmath,amssymb,amsthm,booktabs}
\usepackage{tikz}
\usetikzlibrary{arrows.meta,positioning,calc,decorations.pathmorphing}
\usepackage[colorlinks=true,citecolor=blue,urlcolor=blue,linkcolor=blue]{hyperref}

\newcommand{\R}{\mathbf{R}}
\newcommand{\C}{\mathbf{C}}
\newcommand{\X}{\mathbf{X}}
\newcommand{\vu}{\mathbf{u}}
\newcommand{\vw}{\mathbf{w}}
\newcommand{\vc}{\mathbf{c}}
\newtheorem{assumption}{Assumption}
\newtheorem{proposition}{Proposition}
\newtheorem{corollary}{Corollary}
\theoremstyle{remark}
\newtheorem{remark}{Remark}
\makeatletter
\def\ps@pprintTitle{\let\@oddhead\@empty\let\@evenhead\@empty
  \def\@oddfoot{\footnotesize Technical report\hfill\thepage\hfill 10 December 2026}
  \let\@evenfoot\@oddfoot}
\makeatother
\begin{document}
\begin{frontmatter}
\title{Exposure timing ambiguity in GNSS-assisted self-calibrating UAV photogrammetry: invariances, identifiability, and timing without exposure feedback}
\author[sztaki,umich]{B\'alint Vanek\corref{cor}}
\cortext[cor]{Corresponding author. E-mail: vanek@sztaki.hu}
\address[sztaki]{HUN-REN Institute for Computer Science and Control (SZTAKI), Kende u. 13--17, 1111 Budapest, Hungary}
\address[umich]{Department of Electrical Engineering and Computer Science, University of Michigan, 1301 Beal Avenue, Ann Arbor, MI 48109, USA}
\begin{abstract}
This report accompanies an article on time-tag errors in GNSS-assisted, self-calibrating UAV photogrammetry. It gives the derivations, the numerical identifiability and coverage studies, the timing procedures and the supporting analyses that the article summarises. For an ideal block (camera fixed to the airframe, nadir images, constant air-relative velocity and wind, level terrain, no distortion), a common time-tag error has an exactly equivalent solution: the principal point absorbs the airframe-fixed displacement, and the wind displacement translates the object space, with unchanged residuals. A least-squares split of the trajectory displacements predicts both for real blocks. Errors of $-50$ to $+100$~ms injected into fixed-wing blocks and processed with commercial software moved the checkpoints by 83 to 105\% of the prediction and the principal point by 96 to 101\%. A least-squares adjustment of a synthetic block built from the trajectory, the image orientations and the terrain reproduces the checkpoint shifts to 0.4--1.1~cm horizontally. A two-term balance of prior weight against depth information describes whether the principal point absorbs an uncorrected error or the camera residuals show it; a camera pitch breaks this balance. On four flights the time offset estimated by self-calibration differed from the electrical exposure event by $-5.3$ to $+5.1$~ms at a formal precision of 0.12--0.16~ms (jackknife 1.6--1.7~ms); time offset, forward lever arm and principal point are exchangeable along the airframe axis. Without a time parameter in the software, three processing runs with the time tags shifted by $-50$, 0 and $+50$~ms estimate the common offset to 1--2~ms, and the time tag of a single image can be checked against its own tie points. Corrupted camera-event records are repaired to 0.1~ms, and images are time-tagged without exposure feedback from the autopilot trigger log and the camera clock to 0.2--1.0~ms on three of four flights; on the test flight the resulting map differed from the event-timed one by a translation of 2.0~cm.
\end{abstract}
\end{frontmatter}

\section{Introduction}
GNSS-assisted aerial triangulation replaces most ground control by camera positions interpolated from a precise trajectory at the image time tags. With uncalibrated cameras the interior orientation is estimated in the same adjustment. The two operations interact: an error in the time tags moves every camera along its velocity, and the self-calibration may absorb part of this displacement into the camera model. Whether the remainder is visible in the adjustment, harmless for the map, or harmful but invisible is a structural property of the estimation problem, not of a particular sensor.

The practical motivation is the growing use of low-cost platforms whose camera--GNSS synchronisation is fragile or absent: an event input corrupted by electrical ringing, missed or duplicated events, or no hardware link at all. An acquisition can rarely be repeated, so the question is what can be recovered in processing and how large the remaining map error is.

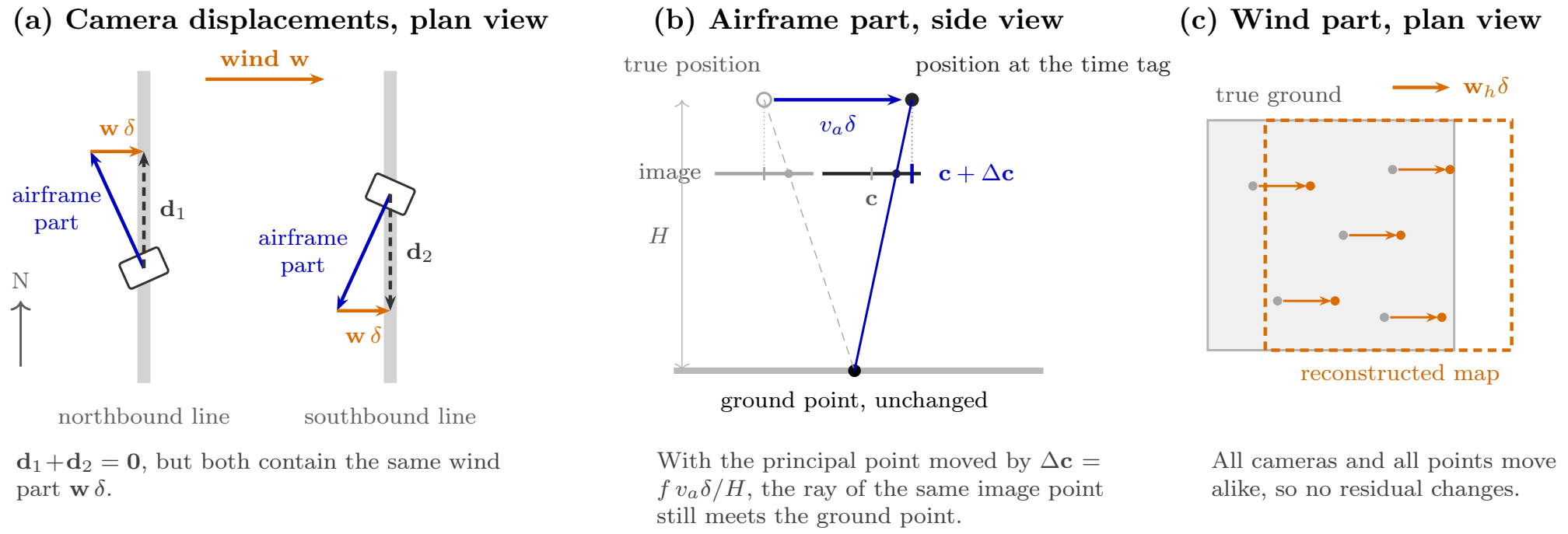
\begin{figure}[htbp]
\centering
\resizebox{\linewidth}{!}{\input{fig_concept}}
\caption{Decomposition of a time-tag error $\delta$ in a block flown across the wind. (a) In plan view, the camera displacements on opposite ground tracks, $\mathbf d_1$ and $\mathbf d_2$, cancel in the mean. Each consists of an airframe-fixed part $\bar{\mathbf R}_i^{\mathsf T}\mathbf u\,\delta$, which is the same in camera axes on both tracks because the aircraft crabs into the wind, and of a wind part $\mathbf w\,\delta$, which is the same in the world. (b) In a self-calibrating adjustment with firm position priors the first part is absorbed by the principal point, while the second translates the reconstructed object space by $\mathbf w_h\delta$ (Corollary~\ref{cor:tol}); with loose priors or a held interior orientation the error appears in the camera residuals and the map shift approaches the mean camera displacement $\bar{\mathbf d}$ (Remark~\ref{rem:share}).}
\label{fig:concept}
\end{figure}

Much of this is known qualitatively. \citet{blazquez2012time} show that, to first order, a synchronisation error and a principal-point error of a camera aligned with the aircraft axes have the same effect, and conclude that two flying heights or a pre-calibrated camera are needed to separate them. \citet{rehak2017} estimate the delay of a consumer camera on a small fixed-wing aircraft, discuss its absorption by the principal point and the equivalent role of the lever arm, and recommend several flight levels or parameters fixed from another project. In their self-calibrated block flown along the wind without ground control, correcting a delay of $-6.2$~ms shifted the mean along-track checkpoint error from $+16$ to $-2$~mm \citep[Table~6]{rehak2017}. The question taken up here is the size and direction of the translation that remains when the wrong time is \emph{held}, together with the principal-point change, in particular in a balanced cross-wind block. Temporal calibration strategies are compared by \citet{laforest2019}, and degenerate motions for temporal calibration are studied in visual--inertial estimation \citep{yang2019,yang2023}. What is missing is a statement of what exactly is invariant, which part of the error reaches the object space of a block without ground control, and a quantitative test. This report makes the following contributions for the GNSS-assisted, self-calibrating setting.
\begin{itemize}
\item Exact invariances of the image observations and trajectory priors under a common time-tag error in an explicit ideal model: an airframe-fixed part is absorbed by the principal point and a wind part translates the object space (Section~\ref{sec:theory}). A decomposition of the trajectory velocities extends the prediction to real blocks without air data.
\item A real-data test with independent commercial software: time-tag errors of $-50$ to $+100$~ms injected into a fixed-wing block move the checkpoints and the principal point by 93\% and 96\% of the amounts predicted from the trajectory (along the predicted vector and along the flight axis); in a cross-grid block and its two halves the figures are 83 to 105\% and 100\%, where a map that followed the mean camera displacement would be wrong by 7 to 18~cm. An adjustment of a synthetic block built from trajectory, image orientations and terrain reproduces the pattern of the checkpoint shifts with horizontal root-mean-square differences of 0.4 to 1.1~cm (Section~\ref{sec:curve}).
\item The sources of timing information when the ideal conditions are violated, tested in synthetic blocks: relief supplies information, lens distortion does not, and one ratio of the prior weight to this information decides whether the principal point absorbs an uncorrected error or the camera positions show it (Sections~\ref{sec:numerics} and~\ref{sec:curve}).
\item Evidence from four flights that the formal precision of a self-calibrated time offset is misleading: the estimates differ from the electrical exposure event by several milliseconds, time offset, forward lever arm and principal point being exchangeable along the airframe axis (Section~\ref{sec:latency}).
\item A repair procedure for corrupted event records and a time-tagging procedure without exposure feedback, with their end-to-end effect on checkpoints (Sections~\ref{sec:methods} and~\ref{sec:endtoend}), and two checks that need no time parameter in the software: three runs with shifted time tags for the common offset, and a check of the time tag of each image against its tie points (Section~\ref{sec:later}).
\end{itemize}
The theoretical results hold under the stated assumptions; the experiments show how far they carry over to real blocks. Figure~\ref{fig:concept} summarises the central result.

\textbf{Relation to the companion article.} A shorter article \citep{vanek2026article} presents the main results for a journal readership: the split of a common error, its test on reprocessed blocks including a prediction fixed in advance and a second airframe with the opposite camera mounting, the weighting regimes in which the error is hidden or visible, and the per-image errors of a low-cost timing chain with their repair. This report is the long version behind it. It contains what the article cites but does not repeat: the full set of invariances and remarks (Section~\ref{sec:theory}), the numerical identifiability and coverage studies (Section~\ref{sec:numerics}), the event repair, the clock bridge and the estimation of the latency from the imagery (Sections~\ref{sec:methods}, \ref{sec:latency} and~\ref{sec:endtoend}), the GNSS processing, and the settings scan of the synthetic blocks (Section~\ref{sec:curve}). Tests that were added after the first version of this report and are documented in the article are summarised in Section~\ref{sec:later}, so that the two texts agree. The article does not depend on results that appear only here, apart from the items it cites explicitly. The article names the flights after their character; this report keeps the working names of the data files. G22 of this report is the Grid flight of the article, F6 and F1 are Hills-1 and Hills-2, S19 (the Hornet flight) is the VTOL flight, H3 the EVE10 flight and J23 the 21-mm flight.

Section~\ref{sec:related} reviews related work. Section~\ref{sec:model} defines the measurement model and Section~\ref{sec:theory} derives the invariances and the identifiability conditions, which Section~\ref{sec:numerics} examines numerically. Section~\ref{sec:methods} presents the event repair and the timing procedure without exposure feedback. Sections~\ref{sec:demo} and \ref{sec:results} describe the test system, the flights and the results, followed by the discussion and the conclusions.

\section{Related work}\label{sec:related}
\subsection{GNSS-assisted aerial triangulation and its systematic parameters}
Kinematic GNSS control entered aerial triangulation together with additional parameters that absorb systematic position errors, classically a shift and a drift per strip \citep{ackermann1992}; relative aerial control removes constant position errors by differencing consecutive camera positions \citep{blazquez2012relative,skaloud2014}. Raw inertial and image observations can also be adjusted jointly \citep{cucci2017}; here a trajectory estimated beforehand enters the BA as camera-centre priors. For small unmanned aircraft, the lever arm and the block geometry (cross flights, several heights) determine how far assisted reconstruction can dispense with ground control \citep{gerke2016,daakir2017,zhou2018,hasheminasab2020}, and custom direct-georeferencing systems require calibration and independent validation \citep{gabrlik2018}.

\subsection{Temporal calibration and motion degeneracy}
\citet{blazquez2012time} introduce a synchronisation offset as a calibration parameter of integrated sensor orientation, estimated through the platform velocity. They note that a time error shifts the camera by the velocity times the error, that a principal-point error has a similar, scale-dependent effect for a camera aligned with the aircraft axes, and that valid block configurations are two flying heights or a pre-calibrated camera; moderate velocity differences between strips did not separate the two. \citet{rehak2017} estimate the delay of a consumer camera jointly with an image block of a small fixed-wing aircraft, with ground control and with lines flown with and against the wind, and discuss the correlation of the delay with the principal point and the lever arm and the use of several flight levels. They also report a block without ground control in which correcting a delay of 6.2~ms changed the mean along-track checkpoint error by 1.8~cm \citep[Table~6]{rehak2017}. \citet{laforest2019} compare direct and indirect temporal calibration strategies for GNSS/INS-assisted UAV imagery. Continuous-time calibration \citep{furgale2013}, online camera--IMU time offsets \citep{li2014,qin2018} and observability under degenerate motion \citep{yang2019,yang2023} provide the estimation-theoretic context; camera/global-pose sensor calibration is treated by \citet{song2024}. Constant-velocity degeneracy is common to these settings. The present work adds the exact form of the equivalence for a stated ideal model, the split of the camera displacement into a part that is constant in camera axes and a part that is constant in the world, the consequence that the latter translates a block without ground control, and a quantitative test of both with injected errors.

\subsection{Self-calibration, stability of the interior orientation and height accuracy}
The projective coupling between interior and exterior orientation in self-calibration is classical \citep{fraser1997}. The stability of the interior orientation of consumer cameras has to be tested, not assumed \citep{habib2005}; changes of the principal point with the seating of sensor and lens mount are documented \citep{riekezapp2009}. Small reprojection residuals do not imply accurate topography \citep{james2014,james2017}. Blocks georeferenced by on-board GNSS alone repeatedly show a systematic height error that is linked to the self-calibrated focal length and is removed by a single ground control point or by image geometry that decorrelates focal length and height \citep{benassi2017,forlani2018,przybilla2020,stroner2021}. The height offsets of the present blocks belong to this class (Section~\ref{sec:vertical}).

\subsection{Image formation and optical timing}
Row-dependent exposure requires rolling-shutter models \citep{vautherin2016,zhou2020}; a single effective exposure epoch per image is assumed here, which neglects the curtain travel of the focal-plane shutter (Section~\ref{sec:discussion}). Oblique-image scale depends on position and direction \citep{maset2024}. \citet{gnssstereo2025} time-tag the exposure signal of two cameras of the model used here against GNSS time and evaluate it with an optical reference; their findings on this signal, obtained with the mechanical shutter, are used in Section~\ref{sec:discussion}.

\section{Problem formulation}\label{sec:model}
Image $i$ is exposed at $t_i+\tau$, where $t_i$ is the available time tag and $\tau$ an unknown offset (common to all images unless stated otherwise). The exposure epoch is an effective epoch of the whole image; with a focal-plane shutter, rows are exposed at slightly different times, which is neglected here (Section~\ref{sec:discussion}). The BA estimates the camera rotations $\R_i$ (world to camera), the camera centres $\C_i$, the object points $\X_j$ and the interior orientation $\boldsymbol\kappa=(f,\vc,\mathbf k)$ with principal point $\vc$ and distortion $\mathbf k$, from
\begin{equation}
 \mathbf z_{ij}=\vc+f\,\mathbf d\!\left(\frac{[\R_i(\X_j-\C_i)]_{xy}}{[\R_i(\X_j-\C_i)]_{z}};\mathbf k\right)+\boldsymbol\epsilon_{ij},
 \label{eq:image}
\end{equation}
and camera-centre priors $\C_i\approx\C(t_i+\tau)$ derived from the antenna trajectory $\mathbf p_A(t)$, the attitude and the lever arm,
\begin{equation}
 \C(t)=\mathbf p_A(t)+\bar\R(t)^\mathsf{T}\boldsymbol\ell .
 \label{eq:lever}
\end{equation}
Here $\bar\R(t)$ is the camera attitude prescribed by the navigation solution and a fixed boresight, and $\boldsymbol\ell$ the lever arm in camera axes. The BA rotations $\R_i$ are free unknowns initialised with $\bar\R(t_i)$; in the ideal model of Section~\ref{sec:theory} the two coincide. The time offset thus enters only through the priors; the priors are treated as fixed functions of $\tau$ (the trajectory is not re-estimated).

\begin{assumption}[Rigid mount, known lever arm]\label{as:lever}
The camera is fixed to the airframe and the lever arm $\boldsymbol\ell$ is measured on the airframe to the camera's projection centre; it is not estimated. (The effect of an error in it is given in Remark~\ref{rem:lever}.)
\end{assumption}
\begin{assumption}[Ideal motion]\label{as:vel}
Over each flight line and over the interval spanned by $\tau$ and its perturbations, the camera centre moves on a straight line at constant velocity (the trajectory is affine in time) with constant attitude, and $\dot\C_i=\bar\R_i^\mathsf{T}\vu+\vw$, where $\vu$ is the air-relative velocity in camera axes and $\vw$ the wind. For a rigid mount without sideslip in steady straight flight, $\vu$ is the same for all images (the airspeed along the camera axis that corresponds to the body-forward direction), whereas $\bar\R_i^\mathsf{T}\vu$ points in nearly opposite directions on opposite flight lines. With a cross wind the airframe crabs into the wind on both tracks, the headings differ from reciprocal by twice the crab angle, and the two air-velocity vectors do not reverse exactly; nothing below requires that they do.
\end{assumption}
Real trajectories satisfy Assumption~\ref{as:vel} only locally. Two terms are neglected. An attitude change during $\delta$ changes the rotated lever arm by $(\mathrm d\bar\R^{\mathsf T}/\mathrm dt)\,\boldsymbol\ell\,\delta$. This term is first order in $\delta$; if $\dot\C$ denotes the velocity of the camera centre including the lever arm, it is already part of the linear term. Accelerations add the second-order remainder $\tfrac12\ddot\C\delta^2$. For $\delta\le10$~ms in straight flight both are below 1~mm; at the injected $\pm50$ to $100$~ms of Section~\ref{sec:curve} they are not negligible a priori, and their effect is part of what the injections measure. The proofs below assume constant attitude on each line and are not affected.

\section{Invariances and identifiability}\label{sec:theory}
\begin{proposition}[Common translation]\label{prop:translation}
If the trajectory $\C(t)$ is affine with one world velocity $\mathbf v$ over all images (a single flight direction at constant ground velocity and attitude), the substitution $\tau\to\tau+\delta$, $\C_i\to\C_i+\mathbf v\delta$, $\X_j\to\X_j+\mathbf v\delta$ leaves Eq.~\eqref{eq:image} and the priors exactly unchanged for any terrain, interior orientation and distortion model.
\end{proposition}
\begin{proof}
$\X_j-\C_i$ is unchanged, and $\C_i+\mathbf v\delta=\C(t_i+\tau+\delta)$ because $\C$ is affine.
\end{proof}
When the images do not share one velocity, the substitution leaves a mismatch $(\dot\C_i-\mathbf v)\,\delta$ in the priors, so the information on $\tau$ is carried by the velocity differences between the images.

\begin{proposition}[Airframe-fixed part]\label{prop:pp}
Under Assumptions~\ref{as:lever}--\ref{as:vel}, let all images be nadir and level, the terrain be a plane at depth $H$ from every camera, $u_z=0$, and the distortion be absent ($\mathbf d(\mathbf x;\mathbf 0)=\mathbf x$). Then the substitution
\begin{align}
 \tau&\to\tau+\delta, & \C_i&\to\C_i+(\R_i^\mathsf{T}\vu+\vw)\,\delta, \nonumber\\
 \X_j&\to\X_j+\vw\,\delta, & \vc&\to\vc+f\,\vu_{xy}\,\delta/H \label{eq:pp}
\end{align}
leaves every observation~\eqref{eq:image} and every prior exactly unchanged.
\end{proposition}
\begin{proof}
By Assumption~\ref{as:vel} the trajectory is affine on each line, so $\C(t_i+\tau+\delta)=\C(t_i+\tau)+(\bar\R_i^\mathsf{T}\vu+\vw)\delta$ exactly and the priors are unchanged; $\R_i=\bar\R_i$ is kept. In the camera frame, $\R_i(\X_j'-\C_i')=\R_i(\X_j-\C_i)-\vu\,\delta$ because the wind terms cancel. With $u_z=0$ the depth stays $H$, so the normalised coordinate changes by $-\vu_{xy}\delta/H$ and the image coordinate by $-f\vu_{xy}\delta/H$, which the principal-point change cancels exactly (not only to first order). Since $\vu$ and $H$ are common to all images, one principal-point change serves the whole block, including opposite flight lines.
\end{proof}
For a forward-flying nadir camera with image $y$ pointing towards the tail, $\vu=(0,-v_a,0)$ and the principal point moves by $\Delta c_y=-f v_a\delta/H$ on every line. The sign has been verified with the camera model of Section~\ref{sec:numerics}.

\begin{proposition}[Wind]\label{prop:wind}
Under the conditions of Proposition~\ref{prop:pp}, a time-tag error $\delta$ admits an equally good solution whose object space is translated by $\vw\delta$, with all image residuals and priors unchanged. In particular, no comparison of sub-blocks of the same acquisition --- e.g.\ the lines flown in opposite directions --- can detect or compensate this translation.
\end{proposition}
\begin{proof}
Eq.~\eqref{eq:pp} maps a solution to an equally good solution whose object points differ by $\vw\delta$. The same substitution applies to every sub-block with the same $\vw$, so the sub-blocks remain mutually consistent. A cross wind produces a crab angle, i.e.\ a heading different from the track, but no change of the camera-frame velocity $\vu$; it enters only through $\vw$.
\end{proof}
Proposition~\ref{prop:wind} constructs one equivalent solution; it does not by itself determine what an optimiser returns. The substitution~\eqref{eq:pp} maps the set of minimisers at $\tau$ onto the set at $\tau+\delta$. If the block has no other null directions that involve horizontal coordinates, the horizontal object coordinates at the true $\tau$ and at $\tau+\delta$ differ exactly by Eq.~\eqref{eq:pp}, and the following holds. This identifiability condition is an assumption, not a consequence of the geometry. A connected block, at least two headings (otherwise Proposition~\ref{prop:translation} adds a second family) and a datum fixed by the priors are necessary for it but do not prove full rank of the bundle. (Exactly nadir images of a plane at one height also have the null direction of focal length and depth, which does not involve horizontal coordinates.)
\begin{corollary}[Timing contribution]\label{cor:tol}
Under the conditions of Proposition~\ref{prop:pp} and without further null directions, a time-tag error $\delta$ in a self-calibrating block georeferenced by the trajectory alone contributes a horizontal object-space translation $\vw_h\delta$; the airframe-fixed part $v_a\delta$ (about 18~cm per 10~ms at 18~m/s) is absorbed by the principal point.
\end{corollary}
The corollary gives the timing contribution only. The total map error adds the navigation, image-model and survey terms, and relief, tilt, changing velocity and distortion perturb the contribution itself.

\begin{remark}[Prediction for a real block]\label{rem:predict}
The split into an airframe-fixed and a world-fixed part does not require air data. Let $\mathbf d_i=\dot\C(t_i)\,\delta$ be the horizontal displacement that a time-tag error gives to camera $i$, and $\mathbf e_{x,i}$, $\mathbf e_{y,i}$ the horizontal directions of the image axes from the navigation attitude. The least-squares fit
\begin{equation}
 \mathbf d_i\approx\mathbf t+a\,\mathbf e_{y,i}+b\,\mathbf e_{x,i}
 \label{eq:decomp}
\end{equation}
over all images predicts an object-space translation $\mathbf t$ and a principal-point change $(\Delta c_x,\Delta c_y)=(b,a)\,f/H$ in the axes of Eq.~\eqref{eq:image}. Under Assumption~\ref{as:vel}, $\mathbf t=\vw_h\delta$, $a=-v_a\delta$ and $b=0$; in a real block $\mathbf t$ is the part of the displacement that is constant in the world, an effective wind term, and the residual of the fit is the part that neither compensator can take. Here $H$ is a representative depth. The principal-point change that best cancels the image shift over all image points belongs to the harmonic mean of their depths; the flying height above the checkpoints, which is available before processing, is used below. Over flat terrain the two agree (246 against 244~m on G22); over relief they do not: on F6 the harmonic mean depth of the sparse points is 332~m against 303~m, which changes the predicted principal-point change by 9\%. The translation $\mathbf t$ does not depend on $H$. The fit needs at least two headings, and it needs the heading of the camera: for a crabbing aircraft the across-track part of $\mathbf t$ is the along-track displacement times the tangent of the crab angle, so a heading error of 1$^\circ$ that differs between the flight directions changes $\mathbf t$ by $0.017\,v_a\delta$ (1.4~cm per 50~ms, 8\% of the prediction for F6). Section~\ref{sec:curve} compares the prediction with reprocessed blocks.
\end{remark}

\begin{remark}[Candidate sources of information]\label{prop:info}
Let $\mathbf a$ be the whitened derivative of all residuals (images and priors) with respect to $\tau$, and $\mathbf B$ the whitened Jacobian of all other unknowns. The local information on $\tau$ is $\mathcal I_\tau=\mathbf a^\mathsf{T}(\mathbf I-\mathbf B\mathbf B^+)\mathbf a$; by Propositions~\ref{prop:translation}--\ref{prop:pp} it vanishes in the ideal model. Violations of the ideal conditions that make $\mathbf a$ leave the column space of $\mathbf B$ are candidate sources of information:
\begin{enumerate}
\item depth variation $Z_k\neq H$ (relief, tilt, different flight heights): the residual after the principal-point change is $f\vu_{xy}\delta\,(1/H-1/Z_k)$. If the principal point is the only nuisance parameter, this gives
\begin{equation}
 \mathcal I_\tau^{(c)}=f^2|\vu_{xy}|^2\sum_k w_k\left(Z_k^{-1}-\overline{Z^{-1}}_w\right)^2,
 \label{eq:depth}
\end{equation}
an upper bound on the information that remains after the other nuisance parameters (focal length, distortion, rotations, points) are also estimated;
\item motion along the optical axis, $u_z\neq0$, which adds a radial term $f u_z\delta\,\mathbf q/Z$ ($\mathbf q$ the normalised image coordinate) and can correlate with the focal length;
\item ground control together with wind, which makes $\vw\delta$ visible if its datum is held fixed;
\item lens distortion (Remark~\ref{rem:dist});
\item time-varying airspeed or wind, which breaks the commonality of $\vu$ and $\vw$;
\item variations of the velocity in the camera frame (speed changes within the flight lines, pitch variations, vertical air motion): $\delta$ times the deviation of the camera-frame velocity from its mean displaces the cameras in all three axes. This part involves neither the principal point nor the forward lever arm, which are fixed in the camera frame; it is the basis of residual methods of delay estimation \citep{rehak2017} and is used as an independent check in Section~\ref{sec:latency}.
\end{enumerate}
Whether a candidate carries information in a given block is decided numerically (Section~\ref{sec:numerics}). The same depth variation that provides information also limits the absorption: when $\tau$ is held at a wrong value, the residual $f\vu_{xy}\delta\,(1/H-1/Z_k)$ cannot be removed by the principal point and is distributed over the object points, the camera positions and the image residuals (Remark~\ref{rem:share}).
\end{remark}

\begin{remark}[Share of the principal point]\label{rem:share}
Proposition~\ref{prop:pp} is exact on a plane. With depth variation, an adjustment in which $\tau$ is held at a wrong value has two ways of dealing with the airframe-fixed displacement $s=v_a\delta$. It can follow the priors and change the principal point; this leaves the image misfit $fs\,(1/H-1/Z_k)$ of Remark~\ref{prop:info}, which points in opposite directions in the world on opposite flight lines, so that a point observed from both cannot remove it by moving. Or it can leave the priors. If the principal point takes the share $\rho$ of $s$ and the cameras leave their priors by $(1-\rho)s$, the weighted sum of squares per image is $n\rho^2s^2f^2\sigma_h^2/(H^4\sigma_x^2)+(1-\rho)^2s^2/\sigma_C^2$ for $n$ image points with standard deviation $\sigma_x$, priors with standard deviation $\sigma_C$ and terrain heights with standard deviation $\sigma_h\ll H$. It is smallest for
\begin{equation}
 \rho=\frac{1}{1+\Lambda^2},\qquad \Lambda=\sqrt{n}\,\frac{\sigma_C}{\sigma_x}\,\frac{f\sigma_h}{H^2}.
 \label{eq:share}
\end{equation}
In terms of Eq.~\eqref{eq:depth}, $\Lambda^2=(\sigma_C/v_a)^2\,\mathcal I_\tau^{(c)}$ per image: $\Lambda$ compares the accuracy of the priors, expressed as time, with the precision with which the depth variation seen by one image fixes $\tau$. The cameras that do not follow the priors take the object space with them. If $\mathbf t$ is the translation of Eq.~\eqref{eq:decomp} and $\bar{\mathbf d}$ the mean of the displacements $\mathbf d_i$ over the images, the object space is translated by
\begin{equation}
 \mathbf t_\rho=\rho\,\mathbf t+(1-\rho)\,\bar{\mathbf d}.
 \label{eq:mix}
\end{equation}
For $\Lambda\ll1$ the priors rule: the principal point takes the airframe-fixed part, the wind part $\mathbf t$ reaches the map, and the camera-position residuals show nothing. For $\Lambda\gg1$ the tie points rule: the cameras leave their priors by $v_a\delta$, which is visible, the principal point stays, and the map takes the mean displacement of the cameras. The two limits coincide for lines flown along the wind with equal numbers of images ($\bar{\mathbf d}=\vw_h\delta$). They differ most for an aircraft that holds its track across the wind: opposite lines then have opposite ground velocities, $\bar{\mathbf d}=\mathbf 0$, and the map shift is $\rho\,\vw_h\delta$. The same number $\Lambda$ that makes $\tau$ estimable thus decides whether an uncorrected error is absorbed silently or shows up. Eq.~\eqref{eq:share} is a two-term model of relief under a nadir camera, and its scope is narrow. It assumes that every point is observed equally from both directions and that the heights are uncorrelated. It approximates the per-image weighted variance of inverse depth by $\sigma_h^2/H^4$, which holds for small relief, and it centres one shared principal point over observations whose depth distributions differ between images. It also assumes that no other unknown takes part. Once rotations, object points, focal length and distortion are free, only the projected information of Remark~\ref{prop:info} measures what is left, and a count of image points overstates it. Eq.~\eqref{eq:mix} needs an additional hypothesis, that the unabsorbed share is taken up by camera displacements that carry the object space with them; it does not follow from minimising the scalar cost. A camera pitch breaks this hypothesis. In the ideal block of Section~\ref{sec:wrong}, a forward pitch of $10^\circ$ over level ground lowers the share to $\rho\approx0.35$, about as much as 25~m of relief ($\rho=0.48$). The released part, however, goes into the focal length and the block height (height change $+1.58$~m), not into the camera positions, and the map moves by 27.3~cm, where Eq.~\eqref{eq:mix} gives 8.6~cm; for the relief case the rule gives 12.0~cm against 10.7~cm simulated. Eqs.~\eqref{eq:share} and~\eqref{eq:mix} therefore describe relief under a nadir camera; they are not a general law for a real bundle, and values of $\Lambda$ fitted to one block do not predict another. Sections~\ref{sec:wrong} and~\ref{sec:curve} test them. When the principal point is held, the image tilts take a part of its role (Section~\ref{sec:curve}).
\end{remark}

\begin{remark}[Distortion]\label{rem:dist}
In the projection $\mathbf z=\vc+f\,\mathbf d(\mathbf q;\mathbf k)$ a principal-point change is an exact image translation also with distortion. With distortion, the residual of Eq.~\eqref{eq:pp} arises instead because the normalised ray $\mathbf q$ is shifted by $\mathbf a=\vu_{xy}\delta/H$ inside the nonlinear distortion, $f[\mathbf d(\mathbf q-\mathbf a)-\mathbf d(\mathbf q)]+f\mathbf a$, which is not constant over the image. In the simulations of Section~\ref{sec:numerics} the re-estimated distortion, focal length and rotations absorb this residual almost completely: flat blocks remain near-degenerate ($|\mathrm{corr}(\tau,c_y)|>0.9999$). With this lens and camera model, in the configurations tested, distortion thus supplies little timing information. This is an empirical finding, not an exact one: the residual above is not constant over the image.
\end{remark}
\begin{remark}[Lever arm]\label{rem:lever}
If the lever arm were estimated, $\tau$ and the lever-arm component along the camera-axis velocity would be exactly interchangeable for any terrain, $\Delta\tau=-\Delta\ell_x/v_a$ with $\ell_x$ the body-forward component, because $\mathbf p_A(t+\delta)+\bar\R^\mathsf{T}(\boldsymbol\ell-\vu\delta)=\C(t)+\vw\delta$; the exchange is exact together with an object-space translation $\vw\delta$, so with ground control and wind the two would be distinguishable. Assumption~\ref{as:lever} removes this ambiguity; conversely, any error in the forward lever arm appears as a time offset of $-\Delta\ell_x/v_a$ (about 6~ms per 10~cm at 17~m/s). Since a lever-arm error is a camera-fixed displacement, it is also absorbed by the principal point when $\tau$ is held (Proposition~\ref{prop:pp}): time offset, forward lever arm and principal point are three descriptions of a displacement along the airframe axis, and only depth variation separates the principal point from the other two.
\end{remark}
\begin{remark}[Constant-velocity blocks and cross flights]\label{rem:cross}
By Proposition~\ref{prop:translation}, $\tau$ is unobservable without ground control when all images share one world velocity, independently of relief and calibration. Opposite flight lines are one way to break this, not the only one: speed changes or independent constraints also do. Conversely, lines in several directions flown at constant airspeed leave the principal-point family of Proposition~\ref{prop:pp} untouched, because the air-relative velocity is fixed in the camera frame on every heading. A cross-flight pattern at one height therefore does not remove the ambiguity either; cross flights at a second height do, through the depth variation.
\end{remark}
\begin{remark}[Scope: mount and platform]\label{rem:scope}
Proposition~\ref{prop:pp} relies on a camera that turns with the airframe. The general statement is in terms of the ground velocity: its part that is constant in camera axes goes to the principal point, and its part that is constant in the world goes to the object space. For a fixed-wing aircraft, which holds airspeed and crabs, these are the air-relative velocity and the wind. A multirotor that holds ground speed, points along the track and turns by 180$^\circ$ at the line ends has a ground velocity that is itself constant in camera axes: the principal point absorbs the whole displacement and nothing reaches the map. A camera that keeps its orientation in space while the platform flies lines in both directions sees the displacement with alternating sign in its own axes, which the principal point cannot absorb; whether it then appears as a misfit between lines or is taken up by the camera rotations has not been examined here.
\end{remark}
\begin{remark}[Vertical counterpart]\label{rem:vertical}
The well-known coupling of focal length and flying height has the same structure. For nadir images of a plane at depth $H$ without distortion, a height error $\Delta h$ common to all cameras is absorbed exactly by $f\to f(1+\Delta h/H)$ with unchanged object points. A camera-height error that varies over the block has no such compensator. In both cases the self-calibration absorbs the component of a camera-position error that is constant in camera axes over the block, and the remainder goes to the object space or to the residuals. Section~\ref{sec:vertical} gives two examples.
\end{remark}

\section{Numerical verification}\label{sec:numerics}
The invariances were verified with the projection model of the implementation (Brown model with the distortion centred on the principal point, as in Pix4D; code and tests are in the supplementary repository): (i) Proposition~\ref{prop:translation} holds to $10^{-8}$~px over 40~m relief; (ii) Proposition~\ref{prop:pp} holds to $10^{-8}$~px for the distortion-free model, with one common principal-point change for both flight directions, and to better than 0.05~px with the measured distortion; (iii) the relief residual equals $f\vu_{xy}\delta(1/H-1/Z)$; (iv) climbing breaks the invariance.

\subsection{Identifiability}
\begin{figure}[htbp]
\centering
\includegraphics[width=0.55\linewidth]{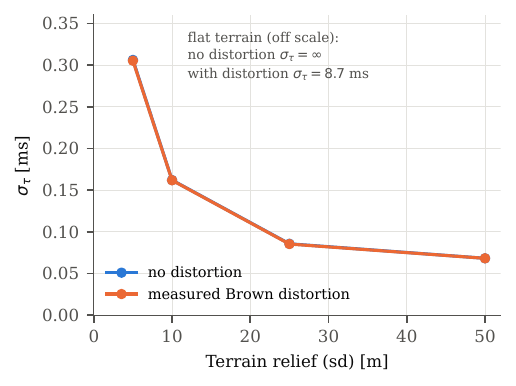}
\caption{Formal precision $\sigma_\tau$ of the time offset in the synthetic block of Table~\ref{tab:numerics} (5~m/s cross wind) as a function of terrain relief (standard deviation of the heights), for a distortion-free camera and for the measured Brown distortion. Flat terrain is off scale.}
\label{fig:identifiability}
\end{figure}

Identifiability was tested with the bundle adjustment of Section~\ref{sec:ba} on synthetic opposite-direction strips at $H=300$~m and 17~m/s airspeed (four strips of ten images; lever arm known, focal length, principal point and distortion free, no ground control, 0.3~px image noise, noise-free priors with 2/2/3~cm accuracy). Only object points inside the physical field of view of the 9504$\times$6336~px sensor are observed; with the measured distortion, rays outside it would fold back into the image and create spurious information. Here $\sigma_\tau$ is the formal precision of one realisation: the inverse normal matrix at convergence scaled by the a~posteriori variance factor of all observation groups.
\begin{table}[htbp]
\centering\small
\setlength{\tabcolsep}{5pt}
\begin{tabular}{llcrrr}
\toprule
Terrain (height sd) & Distortion & Wind [m/s] & $\hat\tau-\tau$ [ms] & $\sigma_\tau$ [ms] & corr$(\tau,c_y)$ \\
\midrule
flat & none & 5 & --- & $\infty$ & --- \\
flat & measured & 0 & $-11.0$ & 7.9 & $-1.000$ \\
flat & measured & 5 & $+1.7$ & 8.7 & $-1.000$ \\
5~m & none & 5 & $-0.06$ & 0.31 & $-0.96$ \\
5~m & measured & 5 & $+0.43$ & 0.31 & $-0.95$ \\
25~m & none & 5 & $-0.03$ & 0.086 & $-0.44$ \\
25~m & measured & 0 & $+0.08$ & 0.084 & $-0.39$ \\
25~m & measured & 5 & $-0.12$ & 0.085 & $-0.43$ \\
50~m & measured & 5 & $-0.01$ & 0.068 & $-0.18$ \\
\bottomrule
\end{tabular}
\caption{Identifiability of the time offset in synthetic self-calibrating blocks (wind across the flight lines). Wind adds no information (Proposition~\ref{prop:wind}); relief does (Remark~\ref{prop:info}); with flat terrain the measured lens distortion leaves the offset practically unidentifiable (Remark~\ref{rem:dist}).}
\label{tab:numerics}
\end{table}
Figure~\ref{fig:identifiability} shows how the information grows with relief; distortion makes no visible difference once relief is present.

\subsection{Coverage of the formal precision}
The formal precision was compared with repeated recoveries in a variant of the block that is closer to a real acquisition: random tilts of 1.5$^\circ$ and a camera-height scatter of 3~m (which also remove the exact focal-length--depth null direction of exactly nadir images at one height), image noise of 1~px, equal to the weight unit of the adjustment as in the real blocks, and navigation errors on the camera-centre priors. Table~\ref{tab:coverage} gives the results of 100 realisations per case. The adjustments were stopped after 40 iterations; on two realisations the estimate was the same to 0.001~ms after 200 iterations and from starting values 7~ms on either side.
\begin{table}[htbp]
\centering\footnotesize
\setlength{\tabcolsep}{4pt}
\begin{tabular}{llrrrrr}
\toprule
Relief & Navigation error & Bias & Empirical sd & Formal $\sigma_\tau$ & Ratio & Coverage \\
\midrule
5~m & white & $+0.01\pm0.09$ & 0.88 & 0.89 & 0.99 & 68 / 95 \\
25~m & white & $-0.01\pm0.03$ & 0.31 & 0.27 & 1.17 & 65 / 91 \\
50~m & white & $-0.04\pm0.02$ & 0.23 & 0.21 & 1.09 & 62 / 93 \\
25~m & white + correlated & $+0.08\pm0.06$ & 0.57 & 0.27 & 2.11 & 44 / 67 \\
\bottomrule
\end{tabular}
\caption{Repeated recoveries of the time offset in the synthetic block (measured distortion, 5~m/s cross wind, image noise 1~px); bias, empirical standard deviation and formal $\sigma_\tau$ in ms, relief as height standard deviation. White: independent errors of 2/2/3~cm per camera; correlated: an additional first-order Gauss--Markov error of the same size with a correlation time of 60~s. Ratio: empirical standard deviation over the root mean square of the formal values; coverage: share of realisations inside the formal 68\% and 95\% intervals, in per cent.}
\label{tab:coverage}
\end{table}
The estimator is unbiased within the sampling error. With white navigation errors the formal precision is realistic (ratios of 1.0 to 1.2, coverage of the 95\% interval 91 to 95\%). With time-correlated navigation errors of the same size the empirical scatter is 2.1 times the formal value. A correctly specified model with realistic navigation errors can thus make the formal $\sigma_\tau$ too small by a factor of two; the factor of fourteen found on a real block (Section~\ref{sec:latency}) is not explained by this.

\subsection{Map error when the time offset is wrong}\label{sec:wrong}
To see what an uncorrected error does to a block with relief, the same synthetic block was adjusted with the time offset held at a wrong value, and the object points were compared with those of the adjustment at the true value (same noise realisation, plain least squares). Table~\ref{tab:wrong} gives the result for $\delta=+50$~ms, for which the wind part $\vw\delta$ is 25~cm across the lines and the airframe-fixed part $v_a\delta$ is 85~cm along them. The response is linear in $\delta$: for 10~ms all displacements are one fifth, and for $-50$~ms they change sign.
\begin{table}[htbp]
\centering\footnotesize
\setlength{\tabcolsep}{2.5pt}
\resizebox{\linewidth}{!}{\begin{tabular}{rccccccc}
\toprule
 & & & & \multicolumn{2}{c}{Shift ratio} & Camera & \\
Relief [m] & $\Lambda$ & $1/(1+\Lambda^2)$ & $c_y$ ratio & heading held & track held & residual [cm] & Deformation E/N/Z [cm] \\
\midrule
5 & 0.21 & 0.96 & 0.95 (0.97) & 1.00 (1.03) & 0.93 & 3.7 (3.8) & 2.0/2.0/2.4 (2.5/2.1/3.7) \\
10 & 0.41 & 0.85 & 0.85 (0.90) & 1.01 (1.06) & 0.81 & 11.5 (10.3) & 4.6/5.0/3.5 (5.3/4.3/7.3) \\
25 & 1.03 & 0.48 & 0.48 (0.57) & 1.06 (1.14) & 0.43 & 38.8 (35.5) & 13.6/15.1/6.3 (12.6/11.8/11.8) \\
50 & 2.04 & 0.19 & 0.21 (0.28) & 1.06 (1.19) & 0.15 & 60.2 (57.6) & 19.7/21.9/7.6 (19.3/21.0/11.0) \\
100 & 3.83 & 0.06 & 0.09 (0.13) & 1.03 (1.12) & 0.05 & 69.6 (67.9) & 22.7/24.0/7.5 (23.7/26.5/8.8) \\
\bottomrule
\end{tabular}}
\caption{Synthetic block adjusted with the time offset held 50~ms from its true value, against the adjustment at the true value (priors of 2/2/3~cm, about 900 image points per image with unit weight at 1~px). $\Lambda$ and the predicted share of the principal point from Eq.~\eqref{eq:share}; $c_y$ ratio: principal-point change over the level-terrain prediction $f v_a\delta/H$; shift ratio: mean object-point shift across the lines over the wind prediction $|\vw\delta|$, for an aircraft that holds its heading and drifts with the wind and for one that holds its track and crabs; standard deviation of the along-track camera-position residuals, and standard deviation of the object-point shifts about their mean. Terrain with uncorrelated point heights; in parentheses a coherent terrain (superposed sinusoids with wavelengths of 170 to 420~m) of the same height standard deviation.}
\label{tab:wrong}
\end{table}
Three things follow. First, the share of the principal point follows Eq.~\eqref{eq:share} without any fitted constant: it takes 95\% of the airframe-fixed part at 5~m relief ($\Lambda=0.21$), half of it at 25~m ($\Lambda=1.0$) and a tenth at 100~m; a coherent terrain lets it take somewhat more. Second, what happens to the map depends on how the aircraft flies (Eq.~\eqref{eq:mix}). If it holds its heading and drifts with the wind, the mean displacement of the cameras is $\vw\delta$ and the object space is translated by the wind prediction within 0 to 19\% for every relief. An autopilot holds the track and crabs; the mean displacement of the cameras is then zero, and the translation falls with the share of the principal point, from 0.93 of the wind prediction at 5~m relief to 0.05 at 100~m. It stays below $\rho\,|\vw\delta|$ by 2 to 8\% of the wind prediction. Third, the part that the principal point does not take appears in the camera positions, which leave their priors by many times the prior accuracy, and in the object space, which is deformed by up to 25~cm (standard deviation) horizontally. With relief and priors of ordinary weight, a large timing error therefore becomes visible in the position residuals; this is the other face of the information of Eq.~\eqref{eq:depth}. For an error of 5~ms, all displacements are a tenth of those in the table: at 25~m relief the deformation is 1.5~cm and the camera residual 4~cm.

The weights enter through $\Lambda$. With priors of 0.6/0.6/0.9~cm ($\Lambda$ smaller by 0.3) the principal point keeps 0.92 of the airframe-fixed part at 25~m and 0.81 at 50~m relief in the track-holding block (Eq.~\eqref{eq:share}: 0.91 and 0.72), the cameras leave the priors by 7 and 20~cm instead of 38 and 59~cm, and the map moves by 0.84 and 0.60 of the wind prediction. Where a given software operates on this scale cannot be read from the accuracies that the user enters, because the number and the weight of its tie points count as well; Section~\ref{sec:curve} determines it for the software used here from the response of real blocks.

\section{Event repair and timing without exposure feedback}\label{sec:methods}
\subsection{Repair of corrupted camera-event records}
\begin{figure}[htbp]
\centering
\resizebox{\linewidth}{!}{\input{fig_system}}
\caption{Onboard interconnection. (a) Healthy: the camera's EXPOSURE output (Power~\&~Control connector, pin~6) is time-tagged by the GNSS receiver's event input. (b) Corrupted time tags: ringing on the event line destroys the falling edge, leaving only the pulse end (about 10~ms later), and missed or extra events lead to images assigned to wrong events. (c) Missing link: no exposure event exists; timing is available only from the autopilot's trigger records and the camera clock.}
\label{fig:system}
\end{figure}
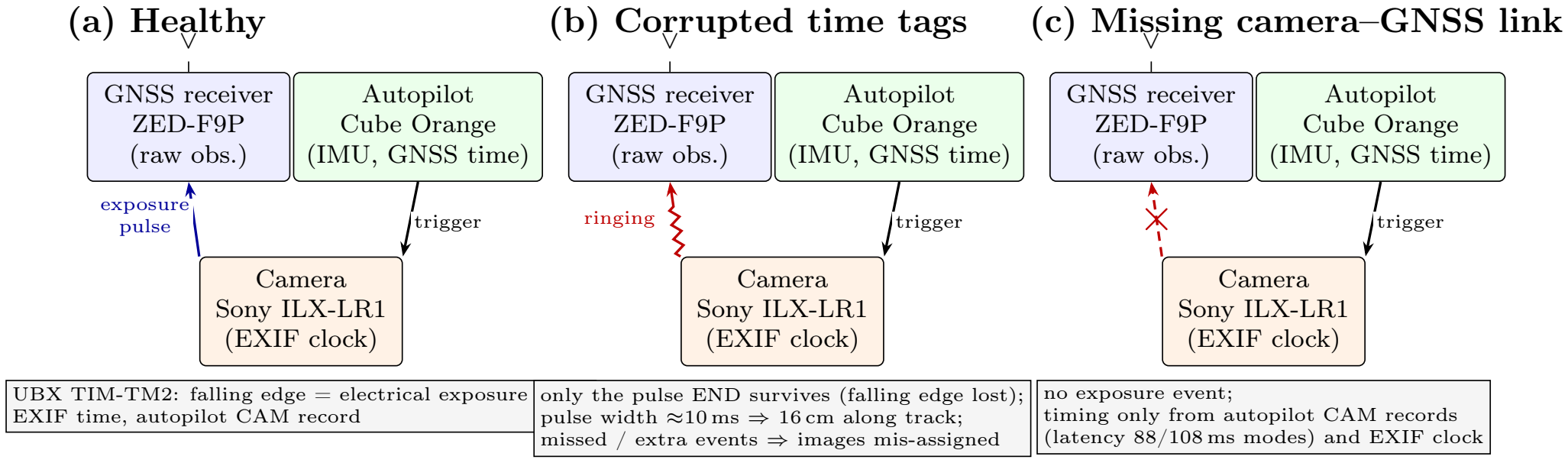
Figure~\ref{fig:system} shows the three onboard configurations considered.
A camera exposure pulse captured by a GNSS event input provides an electrical event epoch, provided that the right edge is used and each event is associated with the right image. Its relation to the effective optical exposure epoch (shutter curtain travel, exposure midpoint) is a separate, camera-specific offset that the event record does not reveal; the electrical epoch is used here as the reference, and agreement with it is not optical timing accuracy (Section~\ref{sec:discussion}).

\begin{figure}[htbp]
\centering
\includegraphics[width=\linewidth]{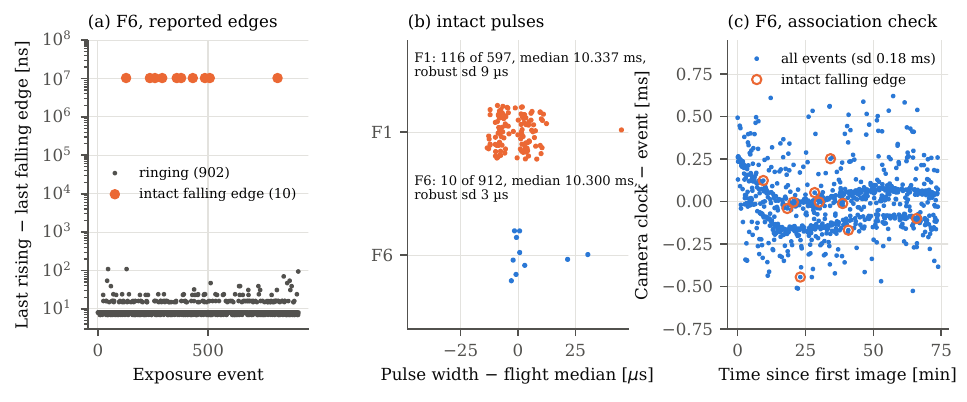}
\caption{Exposure-event records. (a) Flight F6: time between the last rising and the last falling edge reported per exposure. For 902 of 912 events (911 images and one test exposure on the ground) the reported falling edge is a ringing artefact a few nanoseconds before the pulse end; ten events keep the true falling edge 10.3~ms earlier. (b) Width of the intact pulses relative to the flight median on F6 and F1. (c) F6: camera clock minus reconstructed event time after removing an offset and a drift; the scatter is the 1~ms resolution of the camera time stamp.}
\label{fig:events}
\end{figure}

With an open-drain line, ringing on the release edge can overwrite the reported falling edge. The receiver reports only the last rising and the last falling edge per message, so a burst of ringing at the end of the pulse replaces the true falling edge by one that lies a few nanoseconds before the pulse end (Fig.~\ref{fig:events}a). On the flights analysed here the true falling edge survived for fewer than 20\% of the exposures, and on three of them for about 1\%. The pulse width of the intact pulses is constant within a flight to about 10~\textmu s but differs between flights by up to 0.16~ms (Fig.~\ref{fig:events}b), so the falling edge is reconstructed as the pulse end minus the per-flight median width of the intact pulses. The reconstruction error is below 0.1~ms (leave-one-out, 0.01--0.1~ms over five flights), i.e.\ below 2~mm along track. Associating events with images through the camera's own clock (robust offset-and-drift fit of the image time stamps against the event times, Fig.~\ref{fig:events}c) detects images assigned to wrong events; the legacy processing of F6, which paired events and images by order, had assigned three images to wrong events. In the ideal model (Corollary~\ref{cor:tol}), using the pulse end instead of the falling edge (10~ms) is absorbed along the airframe axis but shifts the object space by $\vw\times10$~ms; Section~\ref{sec:curve} shows this shift on real blocks.

The leave-one-out check uses only pulses that survived the ringing. A bench series recorded later tests the reconstruction without this selection. A Schmitt-trigger buffer was inserted between the camera and the receiver (100~$\Omega$ series resistor, 2.2~k$\Omega$ pull-up to 3.3~V, an optional 220~pF capacitor, a 74LVC1G17 buffer and a 33~$\Omega$ output resistor; by design the falling edge is delayed by about 20~ns and the rising edge by less than 1~\textmu s). With it the line no longer rings: in a series of 500 exposures at an interval of 1~s (camera at rest, motors off, 1/1000~s) the edge counter of the receiver advanced by one at every exposure and every message carries both true edges, whereas in ten flight logs without the buffer the counter advanced by 6 to 11 per exposure (median) and the true falling edge survived for 0 to 19\% of the exposures. \textbf{[Author to confirm: camera body of the bench series.]} The 500 widths fall into two groups, 80\% near 10.35~ms and 20\% near 10.2~ms; the flight medians lie near one or the other of these values (10.18 to 10.34~ms), so the two groups belong to the camera, not to the wiring. Within a group the widths scatter by 9 to 15~\textmu s over 50 exposures. Applied to all 500 pulses, the rule ``pulse end minus median width'' reproduces the true pulse start with a root-mean-square error of 0.07~ms, a 95\% error of 0.16~ms and a maximum of 0.20~ms (1.1, 2.8 and 3.5~mm at 17~m/s). The error is dominated by the two width groups, which the leave-one-out value of a flight with few intact pulses cannot show. A delay common to both edges would leave no trace in such a log; the series bounds only the difference between the delays of the two edges (0.05~ms). The buffer has been tested on the bench only, not yet in flight.

\subsection{Timing without exposure feedback}
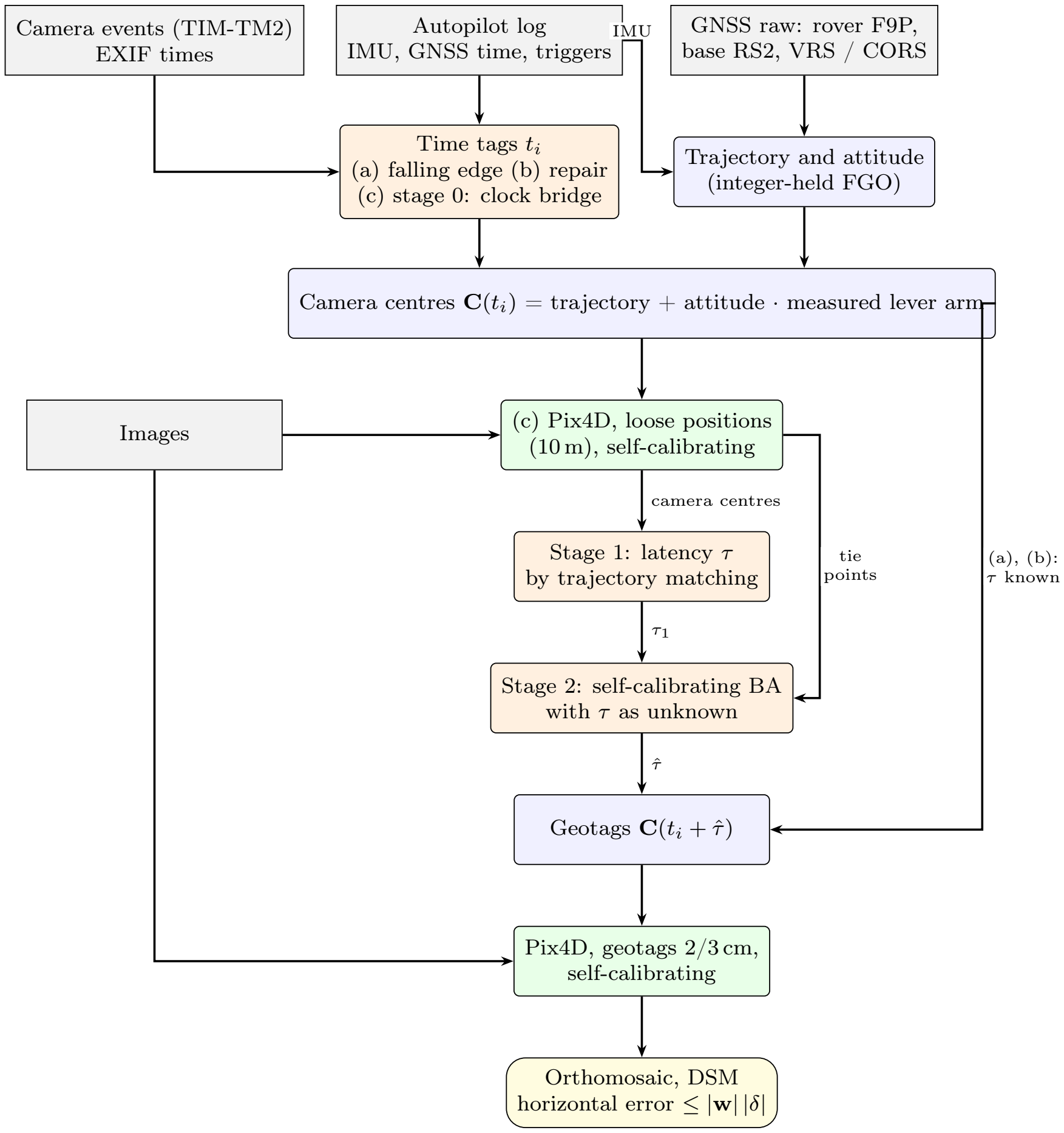
\begin{figure}[htbp]
\centering
\resizebox{0.85\linewidth}{!}{\input{fig_pipeline}}
\caption{Processing pipeline. Time tags come from the event records (a), from repaired event records (b), or from the clock bridge without exposure feedback (c). In case (c) the common latency $\tau$ is estimated by trajectory matching on a loosely georeferenced block (stage 1) and refined in a self-calibrating bundle adjustment (stage 2); in cases (a) and (b) the camera centres go directly into the final processing.}
\label{fig:pipeline}
\end{figure}
The complete processing chain is shown in Figure~\ref{fig:pipeline}.
Without any camera--GNSS link the analysis prescribes the following:
\begin{enumerate}
\item \textbf{Clock bridge.} The autopilot logs a record for every trigger on its own clock. A piecewise-linear map from the autopilot clock to GNSS time is fitted to the GNSS messages in the autopilot log, and the autopilot-to-GNSS latency is removed. Triggers are associated with images through the time offset that aligns all trigger and image time stamps, followed by unique nearest matching; unmatched triggers are reported. The camera clock is fitted to the matched triggers by a robust offset-and-drift model, which averages out the trigger-to-exposure jitter. Each image then has a GNSS time up to one common latency $\tau$.
\item \textbf{Coarse latency.} A photogrammetric block is processed with camera positions at the bridged times and a loose position accuracy (here 10~m). The latency is scanned and, for each value, a similarity transform between the block's camera centres and $\C(t_i+\tau)$ is estimated; the minimum is refined. The scan needs velocity diversity, here opposite flight lines (Proposition~\ref{prop:translation}).
\item \textbf{Fine latency.} A self-calibrating BA with $\tau$ as a global unknown, the measured lever arm, camera-centre priors and robust losses. By Proposition~\ref{prop:pp} and Remark~\ref{prop:info}, its information comes mainly from depth variation; the formal $\sigma_\tau$ is reported together with corr$(\tau,c_y)$ and is not interpreted as accuracy. If an interior orientation of the same, undisturbed camera is available from an event-timed flight, it is held fixed (Section~\ref{sec:latency}). No event record is read in steps 1--3; events are joined to the estimates afterwards, for scoring only. (In the demonstration, the camera-mount boresight used for the initial orientations, 0.48$^\circ$, 1.32$^\circ$ and 0.12$^\circ$ about the camera axes on the first airframe, was estimated once from event-timed blocks; it enters only as an approximation with 1--2$^\circ$ accuracy.)
\item \textbf{Products.} Geotags at $t_i+\hat\tau$ for the final processing; Corollary~\ref{cor:tol} and Eq.~\eqref{eq:decomp} give the timing contribution to the horizontal error for an assumed uncertainty of $\hat\tau$.
\end{enumerate}

\subsection{Self-calibrating adjustment with a time offset}\label{sec:ba}
The adjustment used for the fine stage and for the simulations takes the automatic tie points of the photogrammetric software (a random subset of 200\,000 object points with at least four observations) and estimates the object points, the rotation and centre of every camera, the interior orientation (focal length, principal point, three radial and two tangential coefficients, distortion centred on the principal point) and one time offset $\tau$. The camera-centre priors are the trajectory, interpolated linearly between its epochs at $t_i+\tau$ and reduced with the navigation attitude and the lever arm (Eq.~\ref{eq:lever}), with standard deviations of 2/2/3~cm; the derivative with respect to $\tau$ is the trajectory velocity. Image residuals have unit weight in pixels. Both groups carry a Huber loss (1~px on the norm of the image residual, three standard deviations on the prior). The points are eliminated by a Schur complement and the system is solved with Levenberg--Marquardt damping. The formal covariance is the inverse of the reduced normal matrix at convergence times the a~posteriori variance factor of all observations; directions with a relative eigenvalue below $10^{-9}$ are reported as not estimable.

\section{Test system and data}\label{sec:demo}
\subsection{Platform}
The main platform is a 1.96~m fixed-wing airframe (VTR Believer, derived from the MakeFlyEasy Believer) operated by Ventus-Tech under an EASA Light UAS operator Certificate. A Pixhawk Cube Orange with ArduPilot triggers the camera and logs every trigger. An Emlid Reach M2 (u-blox ZED-F9P) records GNSS observations and time-tags the camera's EXPOSURE output (active low, pin~6 of the Power~\&~Control connector) on its event input (UBX TIM-TM2). The camera is a Sony ILX-LR1 (9504$\times$6336 pixels) with a Sony FE 24~mm F2.8 G lens (SEL24F28G), mounted without gimbal and operated with the mechanical shutter at 1/1000 or 1/1250~s depending on the flight (0.8--1~ms exposure, 14--17~mm of motion at 17~m/s, about 0.3 of the ground sampling distance). One flight uses a fixed-focus Zeiss Ventum 21~mm lens instead, and one flight a second airframe on which the camera sits behind the antenna and is rotated by 180$^\circ$ about the optical axis relative to the first (Table~\ref{tab:flights}).

The lever arm, $(0.098, 0, 0.093)$~m (forward, right, down) on the first airframe, is taken between the antenna phase centre and the image-sensor position mark on the camera body, with a stated uncertainty of 2--3~mm; it has not been re-measured for this study, and the mark is on the camera housing, not on the optical axis. In camera axes the forward lever arm has the same sign on both airframes, because the camera is ahead of the antenna and rotated on the first and behind it and not rotated on the second. The projection centre lies in front of the sensor along the optical axis, i.e.\ in the down component for a nadir mount, so the forward component that couples with $\tau$ (Remark~\ref{rem:lever}) is not affected to first order, and a constant height error of 2--3~cm is absorbed by the focal length (Remark~\ref{rem:vertical}). Interior-orientation values in millimetres follow the convention of the photogrammetric software (35.00~mm sensor width, i.e.\ 3.683~\textmu m per pixel); with the physical pixel pitch of 3.76~\textmu m the focal lengths are larger by 2\%. Values in pixels do not depend on the convention. Table~\ref{tab:system} lists the components.
\begin{table}[htbp]
\centering\small
\begin{tabular}{p{0.24\linewidth}p{0.34\linewidth}p{0.32\linewidth}}
\toprule
Component & Model & Role \\
\midrule
Airframe & VTR Believer (MakeFlyEasy Believer, 1.96~m span); EVE10 on H3 (second airframe); VTR Hornet VTOL on the S\'osk\'ut flight (third airframe) & fixed-wing platforms \\
Flight controller & Pixhawk Cube Orange, ArduPilot & camera trigger, trigger log, IMU \\
GNSS rover & Emlid Reach M2 (u-blox ZED-F9P), 5~Hz & raw observations, event input \\
GNSS base & Emlid Reach RS2 & static base \\
Camera & Sony ILX-LR1, 9504$\times$6336~px & focal-plane shutter, EXPOSURE output \\
Lens & Sony FE 24~mm F2.8 G (SEL24F28G); fixed-focus Zeiss Ventum 21~mm on J23 & no gimbal \\
Lever arm (forward, right, down) & $(0.098, 0, 0.093)$~m; $(0.098, 0, 0.070)$~m with the 21~mm lens; $(-0.080, 0, 0.055)$~m on the EVE10 & from the airframe documentation \\
Corrections & GNSSnet.hu VRS; CORS MGYO for checks & base position \\
\bottomrule
\end{tabular}
\caption{Test system.}
\label{tab:system}
\end{table}

\subsection{GNSS processing}
A Reach RS2 receiver is the base. Its antenna reference point is determined from a GNSSnet.hu virtual reference station (VRS) a few kilometres away, generated near the base height. Because network corrections are interpolated for a point near the ground, the VRS is used only for the static base, and the aircraft (150--320~m above the base) is processed against the physical base. As a check, the base of the Eger flights was also processed against the Gy\"ongy\"os CORS (MGYO, 40.3~km, 106~m lower): the float solutions agree with the VRS-based base within $-5.8$/$+11.4$~cm horizontally and $-5.6$/$+0.7$~cm vertically over three processing variants and two days, so the base height is consistent with an independent reference at the 5--6~cm level of these long-baseline float solutions (which cannot exclude a smaller common bias). The rover trajectory is computed with an integer-ambiguity-resolved double-difference factor-graph estimator; a second estimator fuses it with the autopilot IMU and an in-flight calibrated magnetometer for the attitude that initialises the image orientations. The positions used for the camera priors come from the integer-fixed solution. On H3 they agree with the operator's independent RTKLIB solution within 1.5~cm in height and 0.2~cm horizontally at the exposures, without drift; on the Eger flights they differ from RTKLIB processing of the same observations by about 3~cm in height. These are consistency checks, not accuracy measures.

\subsection{Flights}
\begin{table}[htbp]
\centering\footnotesize
\setlength{\tabcolsep}{3pt}
\begin{tabular}{p{0.19\linewidth}p{0.14\linewidth}p{0.14\linewidth}p{0.14\linewidth}p{0.14\linewidth}p{0.15\linewidth}}
\toprule
 & F6 & F1 & J23 & H3 & G22 \\
\midrule
Date (2026) & 27 Apr & 28 Apr & 23 Jun & 9 Feb & 22 Apr \\
Site & Eger & Eger & Eger & Hatvan & Eger \\
Airframe, camera rotation about the optical axis & first, 180$^\circ$ & first, 180$^\circ$ & first, 180$^\circ$ & second, 0$^\circ$ & first, 180$^\circ$ \\
Lens & 24~mm & 24~mm & 21~mm & 24~mm & 24~mm \\
Forward lever arm & $+0.098$~m & $+0.098$~m & $+0.098$~m & $-0.080$~m & $+0.098$~m \\
Images & 911 & 596 & 694 & 968 & 820 \\
Flight lines & N/S & NE/SW & several directions & NW/SE & grid, 17 E--W and 16 N--S \\
Height above checkpoints & 303~m & 296~m & 263--277~m & 306~m & 246~m \\
Terrain & moderate relief & moderate relief & strong relief, terrain following & flat & moderate relief \\
Wind (autopilot estimate, towards) & 4--5~m/s E & 6~m/s W & 6~m/s SSW & 6.5~m/s W & 7~m/s S \\
Intact falling edges & 10 of 912 & 116 of 597 & 10 of 695 & 176 of 969 & 10 of 820 \\
Checkpoints & 11 & 8 & 18 & 22 & 9 \\
\bottomrule
\end{tabular}
\caption{Test flights. On the second airframe (EVE10, H3) the camera sits behind the antenna and is rotated by 180$^\circ$ about the optical axis relative to the first. Flights F6 and F1 were flown on consecutive days without touching the camera; between G22 and F6 the camera was taken out of the airframe with the lens attached; between H3 and the April flights the lens was removed and refitted several times. In the companion article H3 is the EVE10 flight and J23 the 21~mm flight. F1: 596 images in the edge pair and 594 in the injected pair; its checkpoints lie in valleys, 337~m below the cameras, and 296~m is the median height above ground; eight targets, one of them marked under two labels in the injected pair. The terrain heights of the sparse points have 2--98\% ranges (standard deviations) of 184~m (42~m) on F6, 237~m (60~m) on F1 and 34~m (10~m) on G22; ``relief'' in the text refers to the standard deviation unless stated. On G22 the ground speeds on the north--south lines imply a wind of 4.8~m/s, not the 7~m/s of the autopilot. A sixth flight, S19 (Hornet VTOL, S\'osk\'ut, 19 November 2025, 124 images at 104~m, camera not rotated), enters only through Section~\ref{sec:later}.}
\label{tab:flights}
\end{table}
\begin{figure}[htbp]
\centering
\includegraphics[width=\linewidth]{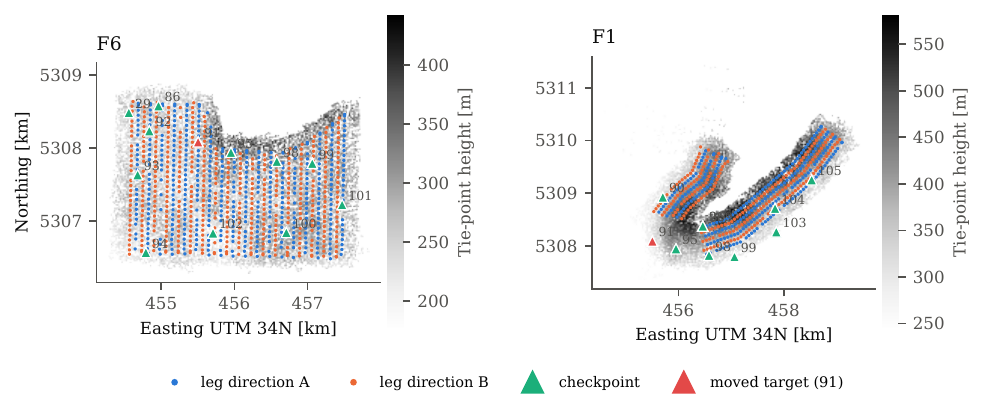}
\caption{Test flights F6 and F1 near Eger, Hungary: camera positions coloured by flight direction over the sparse tie points (grey, by height), and the checkpoints. Target 91 was moved in the field before F6 and is excluded there.}
\label{fig:study}
\end{figure}
Five flights are used in the main sections (Table~\ref{tab:flights}, Fig.~\ref{fig:study}); a sixth, S19, enters through Section~\ref{sec:later}. F6 and F1 are the main test blocks. J23 adds a second lens and strong relief, H3 a second airframe with the opposite lever-arm sign and camera orientation over flat terrain, and G22 a cross-flight pattern; G22 is used for a second injected-error test (Section~\ref{sec:curve}), for the stability of the interior orientation (Section~\ref{sec:latency}) and for the checkpoint statistics. For F6 the depth variation of the tie-point observations, expressed as an equivalent relief $H^2\,\mathrm{sd}(1/Z)$, is 22~m over the block, 16~m within the images, and 6~m within the images after removing a plane per image; for F1 the values are 39, 32 and 6~m.

Ground points were surveyed with an Emlid Reach RS2 receiver in real-time kinematic mode with network corrections of the Hungarian GNSSnet.hu service (fixed solutions averaged over 10~s; precision stated by the manufacturer 1~cm horizontally and 1.5~cm vertically) and are used only as checkpoints; no ground control enters any adjustment. All photogrammetric blocks were processed with Pix4Dmapper with camera-position accuracies of 2~cm (horizontal) and 3~cm (vertical), a free interior orientation (focal length, principal point, three radial and two tangential distortion coefficients) and initial orientations from the trajectory attitude corrected for the camera-mount boresight, with accuracies of 1/1/2$^\circ$. Processing used PIX4Dmapper 4.10.1 (keypoints at full image scale, automatic number of keypoints, aerial grid or corridor matching, calibration for accurate geolocation and orientation, all internal and external parameters optimised; rematching off on F6, the full G22 grid and the F1 edge pair, on for the other runs, the same within each pair; the injected F1 pair used the standard calibration method with geometrically verified matching and rematching).
\begin{table}[htbp]
\centering\small
\setlength{\tabcolsep}{5pt}
\begin{tabular}{lrrrrrrr}
\toprule
Flight & $n$ & dE & dN & dZ & sd E/N/Z & $H$ [m] & dZ/$H$ [\%] \\
\midrule
F6 & 11 & $-0.9$ & $+1.4$ & $+20.6$ & 7.9 / 8.7 / 10.3 & 303 & $+0.068$ \\
F1 & 8 & $-3.5$ & $+7.9$ & $+26$ & 1.9 / 6 / -- & 296 & $+0.09$ \\
G22 & 9 & $-0.1$ & $+2.3$ & $+14.8$ & 2.9 / 1.9 / 4.5 & 246 & $+0.060$ \\
J23 (21~mm) & 18 & $-0.1$ & $-1.7$ & $+9.5$ & 3.2 / 3.0 / 4.7 & 270 & $+0.035$ \\
H3 & 22 & $-2.1$ & $-0.9$ & $+10.1$ & -- / -- / 3.2 & 306 & $+0.033$ \\
\bottomrule
\end{tabular}
\caption{Checkpoint errors (estimated minus surveyed, cm) of the event-timed blocks without ground control. With the operator's trajectory and position accuracies of 5/7~mm, H3 gives $-2.3$, $-1.1$ and $+6.1$~cm (sd 3.6/3.4/3.2). Two of the eight F1 points are suspected survey outliers in the north component.}
\label{tab:cpall}
\end{table}
Table~\ref{tab:cpall} summarises the checkpoint errors of the event-timed blocks. The horizontal means are within 2.5~cm on four flights. All blocks lie above the survey, by 10 to 26~cm (6~cm for H3 with the operator's trajectory); this is treated in Section~\ref{sec:vertical}, and the claims on timing are restricted to horizontal effects and to differences between timing variants of the same block, in which survey errors cancel.

\section{Results}\label{sec:results}
\subsection{Injected time-tag errors}\label{sec:curve}
The time tags of F6 were shifted by $\delta=-50$, $+50$ and $+100$~ms, the camera positions were interpolated again from the same trajectory, and the block was reprocessed with identical settings and identical checkpoint image measurements. All 911 images were oriented in every run. The geotag files carry the navigation attitude as well, and this was interpolated at the shifted times too. The input $\omega,\varphi,\kappa$ therefore changed by 0.15/0.38/0.22$^\circ$ (root mean square) per 50~ms on F6 and by 0.14 to 0.37$^\circ$ on G22. The software uses these angles as initial values, but they can still affect image matching and convergence. The injections therefore test a re-timed operational workflow, not a pure perturbation of the position priors; a position-only control with the unshifted angles, processed later, reproduced the injection (Section~\ref{sec:later}). The unshifted block of this series gives checkpoint errors of $-0.4$, $+1.5$ and $+19.7$~cm (standard deviations 7.1/8.5/9.0~cm); it differs from the block of Table~\ref{tab:cpall} in the initial orientations only. Because the lines run north and south and the wind blows towards the east, the cameras move almost purely along the lines (79~cm per 50~ms on average; block mean $-0.7$~cm east, $+3.0$~cm north). The decomposition of Eq.~\eqref{eq:decomp} nevertheless predicts that the map moves east, by 18.0~cm per 50~ms, and north by 3.6~cm: the airframe crabs into the cross wind, so the image axes are rotated against the track and the fit assigns the cross-wind component to the translation.
\begin{table}[htbp]
\centering\footnotesize
\setlength{\tabcolsep}{3pt}
\begin{tabular}{lrcrrrrc}
\toprule
 & & Mean camera & \multicolumn{2}{c}{Shift east [cm]} & \multicolumn{2}{c}{Shift north [cm]} & Shift, sd \\
Block & $\delta$ [ms] & shift E/N [cm] & obs. & pred. & obs. & pred. & E/N/Z [cm] \\
\midrule
F6, N--S lines & $-50$ & $+0.7$/$-3.0$ & $-16.5$ & $-18.0$ & $-4.5$ & $-3.6$ & 4.7/2.9/6.9 \\
 & $+50$ & $-0.7$/$+3.0$ & $+16.4$ & $+18.0$ & $+4.6$ & $+3.6$ & 5.0/2.6/6.4 \\
 & $+100$ & $-1.4$/$+5.9$ & $+32.6$ & $+36.0$ & $+8.5$ & $+7.1$ & 10.1/5.1/12.6 \\
G22, all lines & $+50$ & $+1.4$/$-15.1$ & $-3.0$ & $-2.6$ & $-21.2$ & $-23.0$ & 2.1/1.0/1.4 \\
G22, E--W lines & $+50$ & $+1.2$/$-0.5$ & $-1.0$ & $-1.3$ & $-18.2$ & $-21.9$ & 3.0/2.2/1.0 \\
G22, N--S lines & $+50$ & $+0.8$/$-29.8$ & $-4.4$ & $-3.8$ & $-25.1$ & $-23.9$ & 3.8/4.2/3.3 \\
\bottomrule
\end{tabular}

\vspace{6pt}
\begin{tabular}{lrrrrrrrc}
\toprule
 & & \multicolumn{2}{c}{$\Delta c_y$ [px]} & \multicolumn{2}{c}{$\Delta c_x$ [px]} & $\Delta f/f$ & Height & Cameras, sd \\
Block & $\delta$ [ms] & obs. & pred. & obs. & pred. & [\%] & [cm] & E/N/Z [cm] \\
\midrule
F6, N--S lines & $-50$ & $-16.20$ & $-16.83$ & $+0.76$ & $+0.85$ & $+0.034$ & $-3.1$ & 1.0/1.2/5.9 \\
 & $+50$ & $+16.24$ & $+16.83$ & $-0.84$ & $-0.85$ & $-0.026$ & $+0.2$ & 1.1/1.4/6.6 \\
 & $+100$ & $+32.47$ & $+33.65$ & $-1.56$ & $-1.70$ & $-0.045$ & $-2.2$ & 1.5/2.1/10.4 \\
G22, all lines & $+50$ & $+20.45$ & $+20.48$ & $-1.28$ & $-0.74$ & $-0.081$ & $+8.6$ & 1.7/1.9/6.6 \\
G22, E--W lines & $+50$ & $+20.39$ & $+20.28$ & $-1.25$ & $-0.57$ & $-0.056$ & $+4.8$ & 1.9/1.5/6.2 \\
G22, N--S lines & $+50$ & $+20.50$ & $+20.58$ & $-0.87$ & $-0.79$ & $-0.075$ & $+7.0$ & 1.8/2.3/7.7 \\
\bottomrule
\end{tabular}
\caption{Blocks reprocessed with time tags shifted by $\delta$: changes against the unshifted block of the same images and the prediction of Eq.~\eqref{eq:decomp}, which uses only the trajectory and the navigation attitude ($H=303$~m for F6, 246~m for G22). Upper part: block mean of the displacement of the input camera positions, mean shift of the checkpoints (paired differences, $n=11$ on F6 and $n=9$ on G22) and standard deviation of the single shifts. Lower part: change of principal point and focal length, mean height change of the checkpoints, and standard deviation of adjusted minus input camera positions, which is 0.8/0.9/4.1~cm in the unshifted block of F6, 1.0/1.0/2.6~cm in that of G22, 1.0/1.0/2.4~cm in that of its east--west lines and 1.4/1.2/2.8~cm in that of its north--south lines.}
\label{tab:curve}
\end{table}
\begin{figure}[htbp]
\centering
\includegraphics[width=\linewidth]{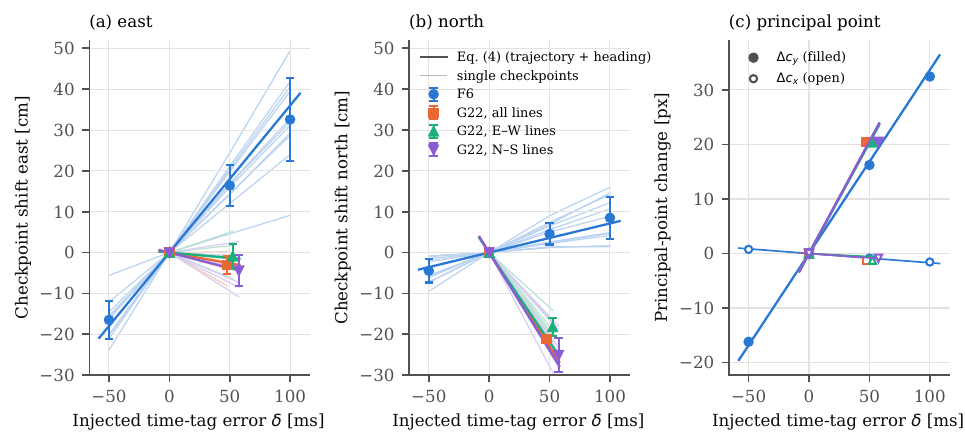}
\caption{Flight F6 (four runs), flight G22 (two runs) and the east--west and north--south lines of G22 processed alone (two runs each) with injected time-tag errors: (a, b) shift of the 11 and 9 checkpoints against the unshifted block (thin lines: single checkpoints; symbols: mean and standard deviation), (c) change of the self-calibrated principal point. Straight lines: prediction of Eq.~\eqref{eq:decomp} from the trajectory and the navigation attitude. The symbols of the three G22 blocks, all at $+50$~ms, are drawn side by side.}
\label{fig:corruption}
\end{figure}
Table~\ref{tab:curve} and Figure~\ref{fig:corruption} compare the prediction with the result. The response is linear and antisymmetric in $\delta$. The east shift of the checkpoints is 0.33~cm/ms, 91\% of the predicted east component. Projected on the predicted horizontal vector, the mean shift is 93.0, 92.5 and 91.6\% of it at $-50$, $+50$ and $+100$~ms with the navigation attitude, and 86\% with the image orientations of the adjusted block (see below). The perpendicular error is 1.2 to 2.0~cm. The nominal standard error of the share is 8 percentage points: the standard deviation of the projections of the single checkpoints divided by $\sqrt{11}$. It is conditional on the prediction and treats the checkpoints as independent. The single checkpoints range from 32 to 138\% of the prediction. The north shift is 4.6 against 3.6~cm per 50~ms. The principal point moves by 0.325~px/ms along the flight axis, 96\% of the prediction, and by $-0.017$~px/ms across it, as predicted. The map therefore moves across the flight lines by about a fifth of the camera displacement, in a direction in which the block mean of the cameras does not move at all, while the displacement along the lines disappears into the principal point.

G22 repeats the test in another geometry and another wind: 820 images in a grid of east--west and north--south lines, flown five days earlier at 246~m, with the wind blowing along the north--south lines (ground speeds of 20.7~m/s southwards and 11.2~m/s northwards). The time tags were shifted by $+50$~ms; all images were oriented. The nine checkpoints moved by $-3.0$~cm east and $-21.2$~cm north against a prediction of $-2.6$ and $-23.0$~cm, i.e.\ by 92\% of the predicted vector, with a standard error of 0.8 and 0.3~cm. The block mean of the cameras moved by $+1.4$ and $-15.1$~cm, so the map did not follow the mean camera displacement here either. The principal point moved by $+20.45$~px along the flight axis against $+20.48$~px predicted. In this block the response is close to a translation: the shifts of the single checkpoints have standard deviations of 2.1, 1.0 and 1.4~cm, against 5.0, 2.6 and 6.4~cm on F6.

The east--west lines of G22 were also processed alone, unshifted and at $+50$~ms (405 images in 17 lines, the same checkpoint measurements). On these lines the wind is a cross wind and the airframe crabs by $16^\circ$ into it. The cameras are displaced by 76~cm east on one half of the lines and west on the other, and their block mean moves by $+1.2$~cm east and $-0.5$~cm north. The prediction is nevertheless a map shift of $-1.3$~cm east and $-21.9$~cm north, across the lines. The checkpoints moved by $-1.0$ and $-18.2$~cm (standard errors 1.0 and 0.8~cm), and the principal point by $+20.39$~px against $+20.28$~px. The map thus moved by 18~cm in a direction in which no camera position had been changed by more than a few centimetres; it moved by 83\% of the prediction, against 92\% in the full grid and 93\% on F6.

The north--south lines alone (409 images in 16 lines) are the complementary case. The wind blows along these lines, and the cameras are displaced by 104~cm on the southbound and by 56~cm on the northbound lines, so that their block mean moves by $-29.8$~cm north. The prediction assigns 80~cm along the image axis to the principal point and $-3.8$~cm east and $-23.9$~cm north to the map. The checkpoints moved by $-4.4$ and $-25.1$~cm (standard errors 1.3 and 1.4~cm), i.e.\ by 105\% of the prediction, and the principal point by $+20.50$~px against $+20.58$~px. The three blocks of this flight have mean camera displacements of $-0.5$, $-15.1$ and $-29.8$~cm north and map shifts of $-18.2$, $-21.2$ and $-25.1$~cm, against predictions of $-21.9$, $-23.0$ and $-23.9$~cm. The map follows the wind displacement and not the mean displacement of the cameras, and a cross pattern does not prevent the shift. The usual quality figures do not flag the error. The mean reprojection error rose from 0.162 to 0.181~px in the full grid, from 0.168 to 0.178~px on the east--west lines and from 0.181 to 0.194~px on the north--south lines, so that the shifted east--west block has a smaller error than the unshifted north--south block; only the height residuals of the camera positions grew clearly (Table~\ref{tab:curve}).

The checkpoints thus move by 83 to 105\% of the predicted vector in the six pairs, with perpendicular errors of 0.1 to 2.0~cm, and for the full grid and its east--west lines the difference from the prediction is several standard errors of the checkpoint mean. The range is descriptive. The three F6 doses share one baseline, and the full grid and its two halves share images and checkpoints, so the six pairs are not six independent tests and do not establish a general accuracy. The simple alternative, a map that follows the mean displacement of the input cameras, fails. It misses the mean checkpoint shift by 17~cm per 50~ms on F6, by 18~cm on the east--west lines of G22, where the mean camera displacement is only 1.2~cm, and by 7 to 8~cm in the full grid and on the north--south lines, where the wind blows along the lines and the mean camera displacement is itself close to the wind displacement. Two properties of Eq.~\eqref{eq:decomp} limit it. First, it depends on the image orientations. On G22 the navigation attitude and the orientations of the adjusted unshifted block give the same prediction within 0.1~cm. On F6 the navigation heading differs from the image orientations by $-1.2^\circ$ on the northbound and by $+0.8^\circ$ on the southbound lines, and with the image orientations the predicted east shift is 19.4 instead of 18.0~cm, so that the observed shift is 86\% instead of 91\% of it: a heading error of $1^\circ$ with opposite signs on opposite lines changes the predicted map shift by 1.7\% of the airframe-fixed displacement. Second, Eq.~\eqref{eq:decomp} describes the response by a translation and a principal-point change only and leaves 8 to 10~cm (root mean square) of the camera displacements unassigned, because the velocity varies within and between the lines; the block has to take up this part in another way.

\textbf{The response as a property of the least-squares solution.} What a block does with the complete displacement field can be computed without the photogrammetric software. For each of the four blocks we built a synthetic counterpart: camera positions at the unshifted input positions, image orientations and interior orientation of the unshifted Pix4D solution, object points at the positions of 3000 of its tie points (10\,000 on F6), and error-free image coordinates in every image that contains a point (about 250 per image). The checkpoints were added as object points. This block was adjusted with the software of Section~\ref{sec:ba} (all eight interior parameters free, plain least squares) with the camera positions of the $+50$~ms run as priors; the solution minus the true configuration is the response. The prior standard deviations were set to 0.6, 0.6 and 0.9~cm at one pixel per image coordinate, the weight at which the camera-position residuals of the synthetic blocks (0.8--1.2, 0.8--1.6 and 5.1--6.7~cm in east, north and height) are those by which the residuals grow in Pix4D. That growth was taken from differences of the variances, 0.7--1.6, 1.0--1.9 and 5.2--7.2~cm. Measured directly as the change of each camera's residual between the paired runs, it is 0.7--1.5, 1.0--1.9 and 4.7--7.0~cm; the two differ by the covariance term $2\,\mathrm{Cov}(r_0,\Delta r)$, most on F6 in height (4.7 against 5.2~cm). What this weight means and how far the results depend on it is examined below. In a second form the object points and image coordinates are real: the tie points that Pix4D exports for the unshifted block (6000 points, 377 image points per image) were adjusted with the same software and the same weights, once with the unshifted and once with the shifted priors, and the checkpoints were triangulated from their image marks in both solutions without entering either.

\begin{table}[htbp]
\centering\footnotesize
\setlength{\tabcolsep}{2.5pt}
\resizebox{\linewidth}{!}{\begin{tabular}{llrrrcccrr}
\toprule
 & & \multicolumn{3}{c}{Mean shift [cm]} & Shift, sd & Correlation & Diff., sd & \multicolumn{2}{c}{Share [\%]} \\
Block & Solution & E & N & Z & E/N/Z [cm] & E/N/Z & E/N/Z [cm] & CP & all \\
\midrule
F6 & Pix4D & $+16.4$ & $+4.6$ & $+0.2$ & 5.0/2.6/6.4 & & & 86 & \\
 & synth. & $+16.2$ & $+4.7$ & $+5.3$ & 5.0/2.6/6.6 & 0.99/0.91/0.96 & 0.7/1.1/1.8 & 85 & 96 \\
 & meas. & $+15.7$ & $+4.2$ & $-0.2$ & 5.3/2.9/7.6 & 0.99/0.94/0.98 & 0.6/1.0/2.0 & 82 & 94 \\
G22, all & Pix4D & $-3.0$ & $-21.2$ & $+8.6$ & 2.1/1.0/1.4 & & & 92 & \\
 & synth. & $-2.8$ & $-21.7$ & $+9.3$ & 2.3/1.2/1.7 & 0.96/0.95/0.92 & 0.7/0.4/0.7 & 95 & 93 \\
 & meas. & $-3.2$ & $-20.7$ & $+7.0$ & 3.5/0.9/3.1 & 0.95/0.35/0.93 & 1.6/1.0/1.9 & 91 & 91 \\
G22, E--W & Pix4D & $-1.0$ & $-18.2$ & $+4.8$ & 3.0/2.2/1.0 & & & 83 & \\
 & synth. & $-0.5$ & $-18.2$ & $+5.4$ & 3.4/2.0/1.6 & 0.99/0.97/0.96 & 0.6/0.5/0.7 & 84 & 89 \\
 & meas. & $-0.6$ & $-18.2$ & $+5.4$ & 2.8/2.6/1.3 & 0.99/0.98/0.96 & 0.4/0.6/0.4 & 83 & 90 \\
G22, N--S & Pix4D & $-4.4$ & $-25.1$ & $+7.0$ & 3.8/4.2/3.3 & & & 105 & \\
 & synth. & $-4.7$ & $-25.7$ & $+7.5$ & 3.9/4.2/3.2 & 1.00/1.00/0.96 & 0.3/0.4/1.0 & 108 & 99 \\
 & meas. & $-4.3$ & $-25.4$ & $+9.6$ & 4.3/4.0/3.7 & 0.99/1.00/0.97 & 0.7/0.4/1.0 & 106 & 97 \\
\bottomrule
\end{tabular}}
\caption{Shift of the checkpoints for a time-tag error of $+50$~ms in Pix4D and in two adjustments with our own software: of a synthetic block built from the camera positions, the image orientations and the tie-point positions of the unshifted block with error-free image coordinates, and of the image measurements exported by Pix4D for the unshifted block. Rows: Pix4D, the synthetic block (synth.) and the exported measurements (meas.). Mean and standard deviation over the checkpoints (11 on F6, 9 on G22), correlation of the single shifts with those of Pix4D, and standard deviation of the differences. Share: horizontal mean shift as a fraction of Eq.~\eqref{eq:decomp} evaluated with the image orientations of the unshifted block, at the checkpoints (CP) and over all object points of the adjustment.}
\label{tab:response}
\end{table}
\begin{figure}[htbp]
\centering
\includegraphics[width=\linewidth]{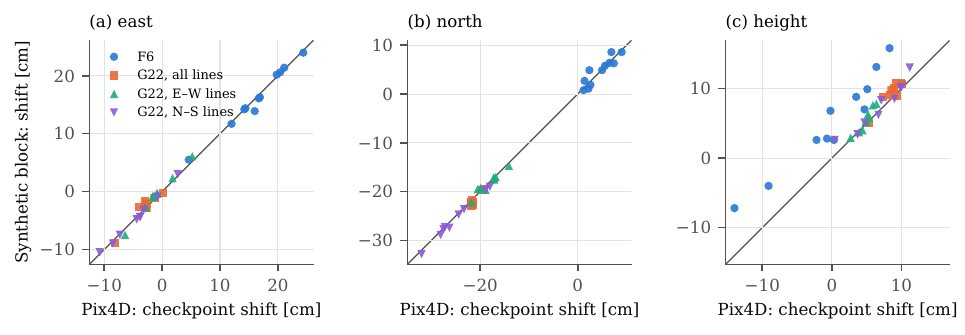}
\caption{Shift of the single checkpoints for a time-tag error of $+50$~ms: Pix4D against the least-squares adjustment of a synthetic block built from the camera positions, the image orientations and the tie-point positions of the same flight, without any image measurement. Lines: equality.}
\label{fig:response}
\end{figure}
Both forms reproduce the pattern of the checkpoint shifts (Table~\ref{tab:response}, Fig.~\ref{fig:response}). Including the mean bias, the root-mean-square differences from Pix4D are 0.4 to 1.1~cm horizontally per component for the synthetic blocks and 0.5 to 1.6~cm for the exported measurements. In height they are 0.9 to 1.1~cm for the synthetic G22 blocks but 5.4~cm on F6, where the synthetic block is biased by $+5.1$~cm; for the exported measurements they are 0.7 to 2.8~cm. This is a calibrated reproduction, not an independent prediction: both forms share the geometry of the commercial solution, and the weight was set from its camera residuals, although no checkpoint shift entered that choice. Over the four blocks the single shifts of the synthetic block correlate with those of Pix4D with 0.96 to 1.00 in east, 0.91 to 1.00 in north and 0.92 to 0.96 in height; the differences have standard deviations of 0.3 to 1.1~cm horizontally, and the horizontal means agree within 0.6~cm. With the exported measurements F6 and the two sub-blocks of G22 are reproduced as closely (0.4 to 1.0~cm) and the full grid less closely (1.6 and 1.0~cm; one checkpoint at the edge of the block differs by 4~cm in east, and the north shifts of this block, which vary by only 1~cm, are not correlated), with horizontal means within 0.7~cm. The agreement of the synthetic block includes the spread on F6, where the east shifts of the 11 checkpoints range from 4.6 to 24.4~cm in Pix4D and from 5.5 to 24.0~cm in the synthetic block. The interior orientation follows as well: the principal point of the synthetic blocks changes by $+15.92$, $+20.05$, $+20.29$ and $+20.42$~px along the flight axis (Pix4D: $+16.24$, $+20.45$, $+20.39$, $+20.50$~px) and by $-0.62$, $-0.99$, $-1.25$ and $-0.69$~px across it ($-0.84$, $-1.28$, $-1.25$, $-0.87$~px), and the focal length by $-0.042$, $-0.079$, $-0.055$ and $-0.078$\% ($-0.026$, $-0.081$, $-0.056$, $-0.075$\%). The mean height changes of the synthetic blocks agree within 0.7~cm on G22 and differ by 5~cm on F6; with the exported measurements the height change on F6 is reproduced ($-0.2$ against $+0.2$~cm, single checkpoints correlated with 0.98), as is the focal-length change ($-0.026$\%). The response of the synthetic block is linear as well: at $-50$ and $+100$~ms on F6 its checkpoints move by $-16.2$/$-4.7$~cm and $+32.4$/$+9.5$~cm east/north on average (Pix4D: $-16.5$/$-4.5$ and $+32.6$/$+8.5$~cm), with correlations of 0.99 in east and 0.92 in north.

Averaged over all object points, the horizontal shift of the synthetic blocks is 96\% (F6), 93\% (full grid), 89\% (east--west lines) and 99\% (north--south lines) of Eq.~\eqref{eq:decomp}, and it varies over the block with standard deviations of 2 to 5~cm. The 11 or 9 checkpoints sample this field and give 85, 95, 84 and 108\%, as they do in Pix4D (86, 92, 83, 105\%). For software that holds the camera positions as firmly as Pix4D does (below), the first-order prediction accounted for 83 to 108\% of the mean of these blocks. This is a descriptive range for correlated comparisons under the stated headings, not a general accuracy. A handful of checkpoints can differ from it by as much again, and the complete response, point by point, is reproduced from the trajectory, the image orientations and the terrain. One reason for the smaller mean on the east--west lines is visible in both solutions: the images of the shifted block are tilted in common about the east axis, by $17''$ in the synthetic block and $19''$ in Pix4D, which moves their nadir points by 2~cm against the predicted shift and differs from a translation of the object space only in the second order of the field angle.

\begin{figure}[htbp]
\centering
\includegraphics[width=0.92\linewidth]{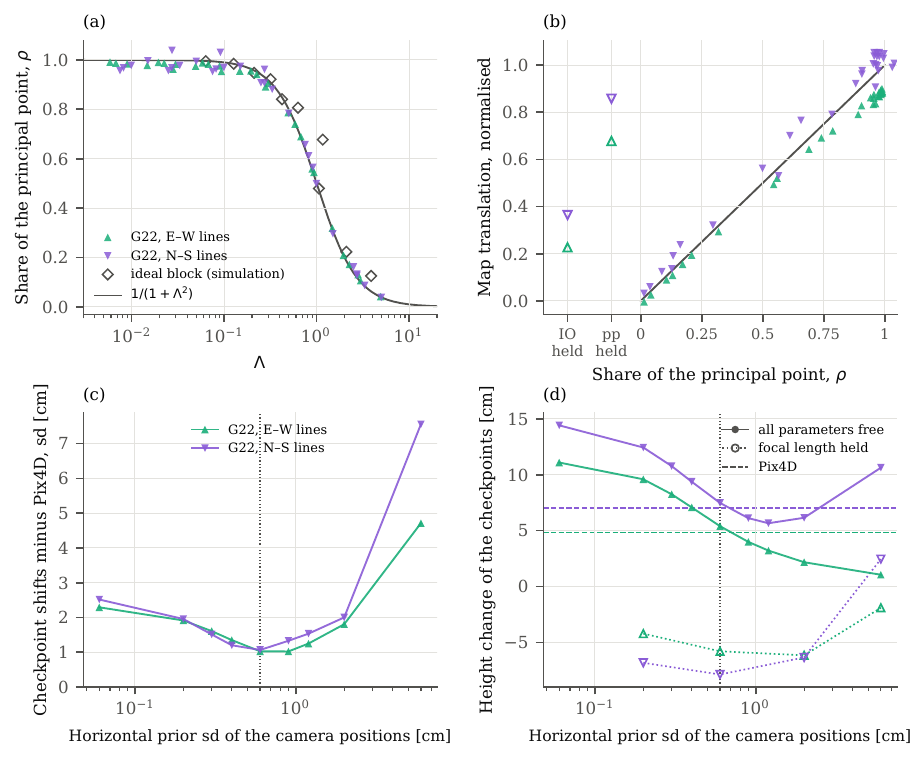}
\caption{Settings scan of the synthetic half-blocks of G22 for a time-tag error of $+50$~ms. (a) Share of the principal point against $\Lambda$ of Eq.~\eqref{eq:share}, for prior standard deviations of 0.06 to 20~cm and the relief multiplied by 0 to 4, with $\sigma_h^2$ replaced by $\sigma_0^2+\gamma\sigma_h^2$ ($\sigma_0$ and $\gamma$ fitted per block); diamonds: the ideal block of Table~\ref{tab:wrong}, without any fitted constant. (b) Translation of the object space on a scale from the mean camera displacement $\bar{\mathbf d}$ (0) to the translation $\mathbf t$ of Eq.~\eqref{eq:decomp} (1), against the share of the principal point; line: Eq.~\eqref{eq:mix}; open symbols: principal point (pp) or whole interior orientation (IO) held, at the reference weight. (c) Standard deviation of the differences between the single checkpoint shifts of the synthetic block and of Pix4D, three components combined, against the prior standard deviation. (d) Mean height change of the checkpoints; dotted: focal length held; dashed: Pix4D. Vertical lines in (c) and (d): reference weight.}
\label{fig:settings}
\end{figure}

\textbf{What the response depends on.} The synthetic blocks allow one setting to be changed at a time, which the commercial software does not: the weight of the camera positions against the image coordinates, the relief, the set of free interior parameters and the source of the image orientations. This was done for the two half-blocks of G22, one flown across the wind and one along it (Table~\ref{tab:settings}, Fig.~\ref{fig:settings}). Four interactions explain the result.

\begin{table}[htbp]
\centering\footnotesize
\setlength{\tabcolsep}{3pt}
\resizebox{\linewidth}{!}{\begin{tabular}{lrrrrrrrrrr}
\toprule
 & \multicolumn{5}{c}{E--W lines (cross wind)} & \multicolumn{5}{c}{N--S lines (wind along)} \\
Setting & $\rho$ & $S$ & $\Delta Z$ & $r_C$ & $r_x$ & $\rho$ & $S$ & $\Delta Z$ & $r_C$ & $r_x$ \\
\midrule
Reference & 0.98 & 89 & $+5.4$ & 1.4 & 0.79 & 0.97 & 99 & $+7.5$ & 1.8 & 0.91 \\
\addlinespace
Prior sd 0.06/0.06/0.09~cm & 0.98 & 88 & $+11.1$ & 0.0 & 1.12 & 0.98 & 93 & $+14.4$ & 0.0 & 1.38 \\
0.2/0.2/0.3~cm & 0.98 & 88 & $+9.6$ & 0.2 & 0.99 & 0.98 & 95 & $+12.4$ & 0.3 & 1.21 \\
2/2/3~cm & 0.90 & 83 & $+2.2$ & 8.1 & 0.66 & 0.88 & 103 & $+6.2$ & 10.1 & 0.73 \\
6/6/9~cm & 0.56 & 53 & $+1.1$ & 34.2 & 0.39 & 0.50 & 112 & $+10.6$ & 39.4 & 0.41 \\
20/20/30~cm & 0.11 & 11 & $-0.1$ & 68.7 & 0.07 & 0.09 & 119 & $+3.5$ & 72.8 & 0.07 \\
Vertical prior sd 0.3~cm & 0.97 & 87 & $+7.9$ & 2.0 & 0.96 & 0.96 & 96 & $+13.1$ & 2.7 & 1.16 \\
Vertical prior sd 2.7~cm & 0.98 & 89 & $+4.3$ & 1.2 & 0.75 & 0.98 & 101 & $+4.5$ & 1.5 & 0.86 \\
\addlinespace
Terrain: plane & 0.99 & 90 & $+4.5$ & 1.2 & 0.60 & 0.95 & 98 & $+7.5$ & 1.6 & 0.71 \\
Relief $\times2$ & 0.96 & 86 & $+6.8$ & 2.3 & 1.19 & 0.97 & 99 & $+7.4$ & 2.8 & 1.31 \\
Relief $\times4$ & 0.89 & 79 & $+8.2$ & 6.2 & 1.96 & 0.96 & 102 & $+7.6$ & 7.3 & 2.13 \\
Relief $\times4$, prior sd 2/2/3~cm & 0.54 & 50 & $-0.6$ & 33.3 & 1.13 & 0.56 & 114 & $+4.0$ & 37.0 & 1.18 \\
\addlinespace
Distortion held & 0.97 & 88 & $+5.1$ & 1.4 & 0.79 & 0.96 & 99 & $+7.4$ & 1.8 & 0.91 \\
Focal length held & 0.99 & 88 & $-5.8$ & 1.5 & 0.79 & 1.01 & 99 & $-7.9$ & 1.9 & 0.92 \\
Principal point held & -- & 68 & $+54.6$ & 3.6 & 1.52 & -- & 103 & $+63.5$ & 4.0 & 1.56 \\
Interior orientation held & -- & 24 & $+4.5$ & 8.2 & 2.40 & -- & 115 & $+0.7$ & 9.0 & 2.50 \\
Interior orientation held, 2/2/3~cm & -- & 14 & $+11.0$ & 41.8 & 1.17 & -- & 121 & $+16.9$ & 43.5 & 1.19 \\
\addlinespace
Navigation attitude & 0.97 & 89 & $+7.4$ & 1.4 & 0.79 & 0.96 & 98 & $+9.3$ & 1.8 & 0.91 \\
\bottomrule
\end{tabular}}
\caption{Response of the synthetic half-blocks of G22 to a time-tag error of $+50$~ms under different settings. In every row one setting differs from the reference: prior standard deviations of 0.6/0.6/0.9~cm at one pixel per image coordinate, real relief (8.5 and 8.7~m standard deviation about the mean plane), all interior parameters free, image orientations of the unshifted Pix4D solution. $\rho$: change of the principal point along the flight axis over that of Eq.~\eqref{eq:decomp}; $S$: mean horizontal shift of all object points, projected on the translation of Eq.~\eqref{eq:decomp}, in per cent of it (the mean camera displacement $\bar{\mathbf d}$ corresponds to 2\% on the east--west and to 121\% on the north--south lines); $\Delta Z$: mean height change of the checkpoints [cm]; $r_C$: root mean square of the horizontal camera-position residuals [cm], for camera displacements of 77 and 85~cm; $r_x$: root mean square of the image residuals [px] of the error-free image points.}
\label{tab:settings}
\end{table}
\emph{Prior weight, tie points and relief decide between the principal point and the camera residuals.} When the priors are loosened or the relief is raised, the principal point takes less of the airframe-fixed part and the cameras leave their priors instead ($\rho$ and $r_C$ in Table~\ref{tab:settings}). The solutions fall on the curve of Eq.~\eqref{eq:share} when the depth variation is written as $\sigma_0^2+\gamma\sigma_h^2$ (Fig.~\ref{fig:settings}a). Both constants are fitted to each block. The curve therefore describes these scans but does not predict a new block; on a third flight (Hornet, $\theta=7.1^\circ$) the same kind of fit gives an effective $\sigma_0$ of 1.7~m, against 4.1~m from the pitch formula below. The first term is present on a plane, because the cameras are pitched: over an image inclined by $\theta$ the depth varies with a standard deviation of 0.29 image heights times $H\tan\theta/f$, i.e.\ 5.4 and 7.6~m for the pitch of $4.4^\circ$ and $6.2^\circ$ of the two half-blocks, and the fit gives 5.7 and 7.2~m. The factor $\gamma$ is 0.58 and 0.50: the real terrain is coherent, and not every point is seen from both directions. With the share of the principal point, the translation of the object space moves from $\mathbf t$ of Eq.~\eqref{eq:decomp} to the mean displacement of the cameras, as Eq.~\eqref{eq:mix} states (Fig.~\ref{fig:settings}b): on the east--west lines, flown across the wind, from $-19.3$~cm north to $-0.4$~cm; on the north--south lines, flown along the wind, from $-23.7$ to $-29.7$~cm, the mean camera displacement being $-0.5$ and $-29.8$~cm. The map shift of a cross-wind block is therefore conditional. It arises because the principal point is free and the camera positions are held firmly; in an adjustment that the tie points dominate, the same error appears as camera-position residuals of the size of $v_a\delta$ and leaves the map of a balanced cross-wind block in place.

\emph{Where the commercial software stands.} In the six pairs of Table~\ref{tab:curve} the principal point took 96 to 101\% of the prediction, and the camera-position residuals grew by 1 to 2~cm for displacements of about 80~cm, on F6 over terrain heights with a standard deviation of 42~m. This is the regime $\Lambda\ll1$. In the scalar model of Eq.~\eqref{eq:share} a share above 0.96 would correspond to $\Lambda\le0.2$, but this describes the response; it does not identify the stochastic model of the software. A prior scale fitted at unit pixel weight cannot do that either, because point sampling, robust weighting, camera constraints and matching all affect the response. The accuracies entered in the software (2 and 3~cm), its 20\,000 image points per image and its mean reprojection error of 0.17~px would give a $\Lambda$ far above 1 in Eq.~\eqref{eq:share}. The software thus holds the camera positions much more firmly against its tie points than the entered accuracies suggest. Its tie points have 3.5 rays on average and mostly connect images of one line, and its internal weights are not documented, so the reason cannot be given; the regime can. The weight of the synthetic blocks is therefore not a free choice, and two observations fix it independently. One is the growth of the camera-position residuals in Pix4D, by which it was set. The other is the agreement of the single checkpoint shifts, which was not used: in both half-blocks it is best at prior standard deviations of 0.6 to 0.9~cm (1.0~cm for the three components combined) and degrades to 1.8 to 2.0~cm at values three times smaller or larger (Fig.~\ref{fig:settings}c). The height change of Pix4D is met at 0.7~cm in both (Fig.~\ref{fig:settings}d). For all tighter priors the mean horizontal shift stays within 0.2~cm on the east--west and 1.2~cm on the north--south lines; with the entered 2/2/3~cm the principal point would take only nine tenths of its share, which Pix4D does not show. The image residuals $r_x$ of the table are not comparable with a reprojection error: the synthetic points are observed in every image that contains them and carry unit weight. In the adjustment of the real measurements of the east--west lines the root mean square of the image residuals rises from 1.70 to 1.89~px; the mean reprojection error of Pix4D rises by 6 to 12\% (above).

\emph{The free parameters decide where the airframe-fixed part goes.} In these blocks, holding the lens distortion changes nothing, and the distortion takes no measurable part in the response. Holding the focal length leaves the horizontal response and changes the height (below). Holding the principal point does not hold the map. The images tilt instead, the tilt takes over about two thirds of the role of the principal point on the east--west lines, and because a tilt differs from a principal-point shift in the second order of the field angle, the focal length changes by $-0.26$\%, the heights by $+55$~cm, and the image residuals double. With the whole interior orientation held, the map shift of the cross-wind block falls to 24\% of Eq.~\eqref{eq:decomp} and the image residuals triple; with the entered accuracies of 2/2/3~cm in addition, it falls to 14\% and the cameras leave the priors by 42~cm. The real measurements of the east--west lines behave in the same way: 73\%, $+65$~cm and $-0.29$\% with the principal point held; 32\% with the interior orientation held, where the image residuals rise from 1.70 to 3.04~px. A calibrated camera thus removes most of the map shift in a cross wind and makes the error visible, in line with the conclusion of \citet{blazquez2012time} for the estimation of the offset. In a wind along the lines it does not help: the map takes the mean displacement of the cameras ($S=115$ to 121\%), which is about the wind displacement, with or without self-calibration.

\emph{Focal length, weight and height.} The height response is the sum of the pitch term $-v_a\delta\tan\theta$ and of $-H\,\Delta f/f$ (next paragraph). With the focal length held only the first remains: the checkpoints move by $-5.8$ and $-7.9$~cm, against $-6.5$ and $-8.5$~cm predicted. The focal-length term depends on the weights (Fig.~\ref{fig:settings}d). On the east--west lines the height change falls from $+11.1$~cm at prior standard deviations of 0.06~cm to $+5.4$~cm at the reference weight and $+2.2$~cm at 2~cm; a vertical prior three times tighter alone raises it by 2.5 and 5.6~cm in the two half-blocks, and the navigation attitude in place of the image orientations by 2~cm. At the reference weight the heights of the three G22 blocks agree with Pix4D within 0.7~cm, but the synthetic F6 block gives $+5.3$~cm against $+0.2$~cm in Pix4D and $-0.2$~cm in the adjustment of the real measurements. The horizontal response can be predicted without knowing the weights of the software precisely; the height response cannot.

\emph{Relief and attitude at the reference weight.} With the object points of G22 moved onto a plane, the horizontal checkpoint shifts change by less than 0.3~cm: the deviations from Eq.~\eqref{eq:decomp} on G22 come from the trajectory, not from the relief or the distortion. With the relief multiplied by four (34~m) the share of the principal point of the east--west lines falls to 0.89 and the map shift from 89 to 79\%. On F6 (42~m, of which 30~m about the mean plane) the plane raises the share of the principal point from 0.950 to 0.967, as Eq.~\eqref{eq:share} with $\gamma=0.5$ gives; it leaves the mean shift (16.1~cm) and the spread (5.8~cm) but changes the single shifts (correlation with Pix4D 0.88 instead of 0.99), so the relief shapes the pattern of the deformation there. With the navigation attitude in place of the Pix4D orientations, so that no result of the photogrammetric processing enters except the positions of the object points, the three blocks of G22 are reproduced equally well horizontally (differences of 0.5 to 0.8~cm, means within 0.6~cm). On F6, where the navigation heading is off by about $1^\circ$, the pattern is kept (correlation 0.98 in east) but the mean east shift comes out 1.5~cm too small (14.9 against 16.4~cm): a heading error of $1^\circ$ with opposite signs on opposite lines changes the prediction by 6 to 8\% on these flights, so a prediction made before any photogrammetric processing is conditional on a usable heading (Section~\ref{sec:later} gives a flight on which the navigation heading was not usable). The scan of Table~\ref{tab:settings} has not been run for the full grid and for F6; for the measured tie points, the prior weight was varied on the east--west lines of G22 and on F6 (Section~\ref{sec:later}).

The response is not a pure translation. At $\delta=+50$~ms the east shifts of the individual checkpoints of F6 range from 4.6 to 24.4~cm (standard deviation 5.0~cm), the height changes have a standard deviation of 6.4~cm, and both scale with $\delta$. The standard deviation of the camera-position residuals in height grows from 4.1 to 6.6 and 10.4~cm, and the focal length changes by $-0.026$\% per 50~ms. This deformation is not noise: the synthetic block reproduces it checkpoint by checkpoint (Fig.~\ref{fig:response}). It is the answer of the block to the part of the camera displacements that neither a translation nor the principal point can take. On G22, with crossing lines and a shorter flight, it is 1 to 2~cm in the full grid and 2 to 4~cm in the two sub-blocks, and it is reproduced as well.

\textbf{Focal length and height.} The focal length and the mean height respond as well, and differently on the two flights: $-0.026$\% and $+0.2$~cm per $+50$~ms on F6, $-0.081$\% and $+8.6$~cm on G22, where the height change is the same on all nine checkpoints (standard deviation 1.4~cm). The pitch of the camera gives a first-order explanation of their sign and scale, though not of their exact size. If the image axis along the flight direction is inclined by $\theta$ (nose up), the principal-point substitution of Proposition~\ref{prop:pp} moves the cameras along an inclined axis, and the equivalent solution contains a height translation of $-v_a\delta\tan\theta$; the three-dimensional form of Eq.~\eqref{eq:decomp} gives $-7.5$~cm for G22 ($\theta=5.3^\circ$) and $-4.2$~cm for F6 ($3.1^\circ$ on average; the lines of F6 descend in one direction and climb in the other by 0.8~m/s, with $0^\circ$ and $6^\circ$ of pitch). In addition, over level ground an inclined camera sees a forward displacement $s=v_a\delta$ as a change of image scale, by $\theta s/H$ across and $2\theta s/H$ along the flight direction, which the focal length takes in part; with camera heights held by the trajectory, a focal-length change of $\Delta f/f$ moves the object heights by $-H\,\Delta f/f$. The observed focal-length changes are $-1.8$ (F6) and $-2.7$ (G22) times $\theta s/H$; in the synthetic block of Section~\ref{sec:wrong}, a common pitch of $3^\circ$ or $5.3^\circ$ changes the response of the focal length by $-2.4$ times $\theta s/H$ at 5~m relief and by $-1.1$ times at 25~m. For G22 the two terms add to $-7.5+19.9=+12.4$~cm against $+8.6$~cm observed, for F6 to $+3.7$~cm against $+0.2$~cm, for the east--west lines of G22 alone ($\theta=4.4^\circ$, focal-length change $-0.056$\%, i.e.\ $-2.2$ times $\theta s/H$) to $-6.5+13.7=+7.2$~cm against $+4.8$~cm, and for its north--south lines alone ($\theta=6.2^\circ$, $-0.075$\%, $-2.1$ times $\theta s/H$) to $-8.5+18.3=+9.8$~cm against $+7.0$~cm. The sum exceeds the observed height change by 2.4 to 3.8~cm in all four blocks. The synthetic blocks, which contain both terms and the remaining response, give $+9.3$, $+5.4$ and $+7.5$~cm at the checkpoints of the three G22 blocks against $+8.6$, $+4.8$ and $+7.0$~cm observed (Table~\ref{tab:response}). A time-tag error thus also shifts the heights of a block flown with a pitched camera, by 0.2~cm/ms on G22; this is far too little to explain the height offsets of Section~\ref{sec:vertical}.

The reprocessed blocks show the error only weakly. All images are oriented, and the scatter of the absolute checkpoint errors is not smallest at $\delta=0$ (6.5/8.1~cm east/north at $-50$~ms against 7.1/8.5~cm at 0). The camera-position residuals do respond: their standard deviation is smallest for the unshifted block in all three components. Their variance grows with the square of the error, however, so that an error of 5~ms would raise the vertical value from 4.10 to 4.13~cm. The response of the single camera residuals to the injected error is linear, and it is used in Section~\ref{sec:latency} as a pattern against which the residuals of the unshifted block are tested.

Two further blocks contain a natural time-tag error of 10~ms, the difference between the pulse end and the falling edge of the event (Section~\ref{sec:methods}). On F1 (wind towards the west, opposite to F6) the pulse-end block is shifted against the falling-edge block by $-4.9$~cm east and $+0.6$~cm north at nine checkpoint marks (eight targets, one marked twice), every one of them between $-3.3$ and $-8.0$~cm east. Eq.~\eqref{eq:decomp}, scaled to 10.2~ms from the prediction of the injected pair of Section~\ref{sec:later}, gives $-4.7$ and $+0.8$~cm: the shift is 102\% of it (nominal standard error 9 points, perpendicular error 0.2~cm). The autopilot wind times $\delta$ gives $-5.9$ and $+0.7$~cm (83\%). The principal point differs by $+3.58$~px along the flight axis against $+3.54$~px predicted. The runs existed before the prediction was made, so this is not a blind test, and the pair is taken as 10.2~ms apart although the median pulse width of the flight is 10.34~ms (1\% of the prediction). On J23 (21~mm lens) the principal point differs by 3.5~px (13.0~\textmu m), against 13.4~\textmu m predicted. Against F6, the map shift of F1 has the opposite sign and the principal-point change the same sign: the map follows the wind and the principal point the airframe.

\subsection{Tests added after the first version of this report}\label{sec:later}
The companion article \citep{vanek2026article} reports further tests on these data. They are summarised here because they close items that the preceding subsection left open; the tables and figures are in the article.

\emph{Position-only control.} On the east--west lines of G22, a run with the camera positions of the $+50$~ms run and the input attitudes of the unshifted run was predicted, in writing and before processing, to reproduce the full injection within 1~cm and 0.3~px. The checkpoints moved by $-1.0$, $-18.2$ and $+5.0$~cm (east, north, up) and the principal point by $+20.40$~px, against $-1.0$, $-18.2$, $+4.8$~cm and $+20.39$~px with re-interpolated attitudes; no single checkpoint differs by more than 0.3~cm. The re-interpolated input attitudes thus have no part in the response.

\emph{A prediction fixed in advance.} For F1 the prediction of Eq.~\eqref{eq:decomp}, its acceptance intervals and the set of checkpoints were committed to version control before the $+50$~ms runs were made: a map shift of $-23.2$~cm east and $+3.9$~cm north and $\Delta c_y=+17.3$~px at the median height above ground of 296~m, with intervals of 80 to 110\% for the share along the prediction, at most 2.5~cm perpendicular to it, and 0.90 to 1.02 for the principal-point share. These runs used the standard calibration method of the software, not that of the other pairs. The principal point moved by $+16.72$~px (0.96, within its interval) and the perpendicular error was 0.7~cm (within its limit), but the test of the map shift failed: the nine checkpoint marks moved by $-26.5$ and $+3.8$~cm, 114\% of the prediction. The interval was narrower than the nominal standard error of these checkpoints (17 points), so the test had little power either way. Evaluated afterwards, the 12\,011 tie points within $0.5H$ of a camera position moved by $-21.5$ and $+2.7$~cm, 92\% of the prediction (bootstrap standard error 4 points). The response is 82 to 87\% over most of the block and up to 250\% in its lowest, western part, where two checkpoints moved by 41 and 54~cm. Fitted in windows of consecutive flight lines, Eq.~\eqref{eq:decomp} gives 88 to 118\% of its block value there, so the excess is not a local change of the wind. The image marks of one of the nine labels (269) sit on the target of another (96), so that label repeats a target; without it the share is 115\%.

\emph{The same pair with the calibration method of the other pairs.} Because the pair above differed from all others in the calibration method, it was processed again from the same two geotag files and with the same checkpoint marks, with the method and the matching options of the other pairs. This is a replication and not a second blind test: the prediction is unchanged, but the acceptance rules were written with the result above known. They were committed to version control before the two runs: 85 to 105\% for the tie points (the primary rule) and at most 2.5~cm perpendicular, 0.90 to 1.02 for the principal-point share, 85 to 120\% for the nine checkpoint marks and at most 2.5~cm perpendicular, and the expectation that the excess in the west persists (more than 130\% at the two western checkpoints, more than 120\% at the tie points west of a stated easting). The 12\,442 tie points within $0.5H$ moved by $-21.5$ and $+0.9$~cm, 91\% of the prediction (bootstrap standard error 5 points), and the nine marks by $-26.3$ and $+3.3$~cm, 113\% (nominal standard error 14 points, 1.2~cm perpendicular). Two rules were missed narrowly: the principal point moved by $+17.75$~px, a share of 1.024, and the tie-point mean lies 2.6~cm off the predicted direction. The second coincides with a common tilt of the images of 27~arcsec between the two runs (5~arcsec in the pair with the standard method), which moves the ground by $+3.1$ and $-3.2$~cm; prediction and tilt together give $-20.1$ and $+0.7$~cm. The excess in the west persisted: the two western checkpoints moved by 39 and 46~cm (169 and 193\%), the tie points west of the stated easting by 147\% (165\% with the standard method) and the others by 85\% (87\%). In bands of 400~m of easting the tie-point share runs from 164\% (190\%) in the west through 104\% (108\%) to between 58 and 91\% (62 and 88\%) over the eastern two thirds of the block. The calibration method is therefore not the cause of the excess, which remains unidentified. At zero offset the two methods differ at the nine marks by 1.5~cm in the horizontal mean and by at most 9.4~cm at one of them.

\emph{Opposite camera mounting and the heading.} On the Hornet flight S19 the camera is not rotated relative to the airframe, so Proposition~\ref{prop:pp} predicts a principal-point change of the opposite sign. At $+50$~ms it moved by $-47.99$~px against $-52.62$~px predicted (0.91), where the Believer flights gave positive changes. The two checkpoints moved by $-7.1$ and $+6.7$~cm and the 2487 tie points by $-9.0$ and $+7.7$~cm, against a predicted $-8.9$ and $+9.0$~cm: 77\% at the two checkpoints and 94\% at the tie points (bootstrap standard error 16 points). With the image orientations of the unshifted block in Eq.~\eqref{eq:decomp} the figures are 88\% and 107\%. The navigation attitude of this prediction comes from a reprocessing of the autopilot log with the compass that the autopilot itself uses. The geotag files of the two Pix4D runs carry an earlier attitude solution, made with a second, disturbed compass, whose heading is off by $-1.8^\circ$ on one line direction and by $+10^\circ$ on the other; with that heading Eq.~\eqref{eq:decomp} gives twice the measured shift (49\% and 59\%). Eq.~\eqref{eq:decomp} needs the heading of the camera; where the navigation heading is in doubt, the image orientations of a first processing supply it. The heights of this block rose by 15~cm at the checkpoints and 17~cm at the tie points, more than the horizontal shift; its optical axis leans forward by $7^\circ$.

\emph{Tie points, common tilt and wind.} Checkpoints are few, so the shift of each block was also measured at its tie points, by intersecting the image measurements exported for the unshifted run with the unshifted and with the shifted solution. On the seven Believer pairs evaluated, the tie points moved by 89 to 104\% of Eq.~\eqref{eq:decomp} (bootstrap standard errors of 2 to 5 points over cells of 300~m), against 83 to 105\% at the checkpoints of the pairs processed with one calibration method. The shortfall on G22 is the common tilt mentioned above. Measured in the Pix4D solutions, the image orientations of the shifted runs are tilted in common by 20, 17 and 8~arcsec (east--west lines, full grid, north--south lines), which moves the ground under the cameras by 2.3, 2.0 and 0.9~cm against the predicted shift; translation and tilt together give 89.7, 91.5 and 96.8\% of the prediction, against 88.7, 91.5 and 96.6\% measured at the tie points. The autopilot wind of G22 (7.2~m/s) is too high: the ground speeds on the north--south lines imply 4.8~m/s, and 4.8~m/s times 50~ms is 23.8~cm, the $\mathbf t$ of Eq.~\eqref{eq:decomp} for these lines (23.9~cm). Fitted in windows of consecutive flight lines, $\mathbf t$ varies within a flight by 8 to 17\% (standard deviation), on F6 between 76 and 130\% of its block value, which is one source of the deformation there.

\emph{Settings changed in the commercial software.} Two controls on the east--west lines of G22 confirm the trade-off of Remark~\ref{rem:share} in Pix4D itself, each against an unshifted run with the same setting. With position accuracies of 20/30~cm entered instead of 2/3~cm, the principal point took 0.50 of the airframe-fixed part, the cameras left their priors by 40~cm along the lines, and the map moved by 47\% of the prediction. With the interior orientation held at that of the unshifted block, the map moved by 35\%, the cameras by 10~cm, and the mean reprojection error rose by 41\%. Intervals predicted from the synthetic blocks before these runs were missed narrowly (principal-point share 0.55 to 0.90, measured 0.50; north shift $-17.3$ to $-11.8$~cm, measured $-10.2$~cm; with the interior orientation held, $-7.3$ to $-5.5$~cm against $-7.9$~cm). The trade-off is thus reproduced in kind, and its size is specific to the software and its weights. With these runs, the statements on the regime of the software rest on two of its calibration methods.

\emph{Prior weight in the adjustment of the measured tie points.} The adjustment of Section~\ref{sec:ba} was repeated on the tie-point measurements exported by Pix4D with the prior standard deviations varied (Huber loss of 1~px on the image residuals, none on the priors; every run met the stopping rule, after 24 to 68 iterations). On the east--west lines of G22 (377 image points per image) the principal-point share is 1.01, 0.96, 0.65 and 0.13 for priors of 0.6/0.9, 2/3, 6/9 and 20/30~cm, the tie points move by 90, 86, 60 and 12\% of Eq.~\eqref{eq:decomp}, and the horizontal camera residuals of the shifted run are 1.2, 7.1, 30 and 71~cm (root mean square); with the image points weighted at 0.5~px and priors of 2/3~cm the share is 0.82. On F6 (277 image points per image) the shares are 0.97, 0.94 and 0.77 for 0.6/0.9, 2/3 and 6/9~cm, with tie-point shifts of 94, 95 and 78\%. The shares lie above the curve of Eq.~\eqref{eq:share} evaluated with the point count and the height standard deviation (on F6 at 2/3~cm, 0.94 where $\Lambda=0.97$ gives 0.51), as the fitted factor $\gamma<1$ of the settings scan leads one to expect. With these few hundred image points per image, priors of 2/3~cm are therefore still on the hidden side. This does not carry over to an adjustment that uses all matches: the 20\,000 image points per image of the commercial software at their reported 0.17~px would give $\Lambda\approx16$ against the entered 2~cm. Whether a given program hides a common error has to be tested by a reprocessing with shifted time tags.

\emph{Reliability of the position observations.} The share of a small error of one camera position that appears in its own residual is the redundancy number of that observation \citep{baarda1968,forstner1987}. Computed from the reduced normal matrix of the synthetic east--west block (253 image points per image, all interior parameters free), its median along track is 0.106 at the reference weight of 0.6/0.9~cm (10--90\%: 0.068 to 0.135), 0.55 at 2/3~cm and 0.91 at 6/9~cm; in height it is 0.75 at the reference weight. The minimal detectable bias along track at the reference weight is 7.6~cm, or 5.0~ms at the median ground speed ($\delta_0=4.13$). This is of the same size as the 5 to 9\% found for along-track velocity deviations in Section~\ref{sec:latency}, and it explains why the vertical camera residuals respond most clearly to a time-tag error.

\emph{Per-image errors.} The synthetic east--west block was also adjusted with time-tag errors that differ from image to image. Independent errors with a standard deviation of 13~ms (camera displacements of 19~cm, root mean square) move the map by about 1~cm, the principal point by at most 0.4~px and the block height by up to 2.5~cm over four draws, and deform the block by 1.0 to 2.4~cm; the camera residuals carry 10 to 11\% of the injected displacements. Errors resampled from the measured trigger latencies of F6 and F1 (Section~\ref{sec:methods}), with their tail, give similar horizontal figures and block heights between $-4.2$ and $+5.9$~cm, while the largest camera residual is 14 to 30~cm although single images are displaced by up to 1.6~m; with Huber losses these images stand out (117 to 161~cm), but the mean shifts are not reduced. One image placed on the next event, 33~m away, moves the block by 13~cm horizontally and 75~cm in height in plain least squares and is isolated by Huber losses on image coordinates and priors (block shift below 0.2~cm). No Pix4D runs exist for these cases.

\emph{The common offset from three runs.} A real block departs from the ideal one through relief, pitch and changes of speed, and these departures can be used without a time parameter in the software. The block is processed three times, with all time tags shifted by $-50$, 0 and $+50$~ms and otherwise identical settings, and in each run the mean along-track camera residual $r$ (adjusted minus given position along the flight direction, averaged over the images) is taken. A wrong time tag pulls the cameras back along track, so $r$ is linear in the total offset, and the error of the given time tags is the shift at which $r$ crosses zero; looser priors make the line steeper without moving the zero crossing. In our adjustment of the exported tie points with priors of 2/3, 10/15 and 20/30~cm, a hidden error of $+20$~ms on the east--west lines of G22 came out as $+19.1$, $+20.2$ and $+20.5$~ms, and correcting the time tags by these values brought the map back to within 0.4~cm of the error-free adjustment, from 7.8~cm. On F6 the same hidden error came out as $+24.4$ to $+24.6$~ms; the extra 4.5~ms is the error of the event-timed tags themselves. On the event-timed tags the north--south lines of G22 gave $+0.3$, $-0.6$ and $-1.2$~ms, F1 $+0.2$, $+0.7$ and $+1.0$~ms, and S19 $-2.7$, $-3.8$ and $-4.2$~ms (positive: tags late). The self-calibrated offsets of Table~\ref{tab:latency} differ between F6 and F1 in the same sense and are 1--2~ms larger. The Pix4D runs of Section~\ref{sec:curve}, processed with the default weights, give $+0.1$~ms on the east--west lines of G22 and $+5.4$~ms on F6, with standard errors of 2.3 and 2.4~ms, because in the hidden regime the line is flat: on G22 it is 35 times flatter than with an entered accuracy of 20/30~cm. The zero crossing measures the total effective delay, that is the error of the time tags, the timing of the shutter and an error of the forward lever arm divided by the speed (Remark~\ref{rem:lever}); with a measured lever arm it is the error of the time tags. The estimates of one block differ by up to 1.5~ms between the weights, so 1--2~ms is a realistic precision, or a map shift of 0.5--1~cm in a wind of 5~m/s. An error $\Delta\ell_x$ of the forward component of $\boldsymbol\ell$, mistaken for a time error, moves the map by $|\vw_h|\,\Delta\ell_x/v_a$ when the tags are corrected, 0.3~cm for 1~cm in a wind of 5~m/s. An interior orientation taken from a loose-prior run of the same block and held in a firm-prior adjustment is not independent: it lowered the block by 5.5~cm on G22 and by 7~cm on F6.

\emph{Drift of the latency.} A linear drift of the latency, as left by the clock bridge (Section~\ref{sec:methods}), is not absorbed by any parameter of the block. Injected into the synthetic east--west block of G22, a drift of 17~ms/h moved the map by 0.2~cm, deformed it by 0.3~cm and left a trend in the along-track camera residuals from which it could be estimated to about 4~ms/h. In the real blocks the same estimate, made line by line from the three runs, is far less certain: without any drift it gave $-18.5$~ms/h on G22 and $+2.2$~ms/h on F6, and an injected drift of 30~ms/h came out as 13.9 and 41.3~ms/h. Correcting even these estimates removed most of the deformation caused by the drift (on F6 from 3.6, 3.3 and 5.8~cm to 1.1, 1.1 and 1.9~cm in east, north and height), but the drift is better removed with a few exposure events.

\emph{Single time tags from the tie points.} The camera residuals hide the error of a single image, but its tie points do not. Each image is oriented again from tie points triangulated without it, with its rotation and a time offset $\hat\delta_i$ along the trajectory as the only unknowns; an along-track displacement moves an image point at distance $Z$ by $fv\hat\delta_i/Z$, a rotation moves all points alike to first order, and the perspective terms of the wide-angle lens and the relief separate the two. $\hat\delta_i$ is the correction of the time tag: a tag that is late by 50~ms gives $-50$~ms. In the unshifted Pix4D solutions, where it should be zero, its robust standard deviation over the images is 3.9~ms on the east--west lines of G22, 8.0~ms on F6 and 9.7~ms on F1, with 377, 277 and 174 image points per image; the formal values are 1.0, 1.7 and 2.4~ms. Within a flight, relief improves the formal precision but not the actual scatter, which is dominated by errors of the single camera positions and tie points. In our adjustment with priors of 0.6/0.9~cm, a time tag made late by 50 and 100~ms was found as 51.5 and 101.4~ms on G22, 47.6 and 97.5~ms on F6 and 54.3 and 103.4~ms on F1; after subtracting the estimate of the same image with its correct tag, 96--99\% of the injected errors are recovered. The reprojection error would not have pointed to the image: on G22 it rose from 1.4 to 2.9~px, a value that four sound images exceed, and on F6 the 2.3~px of the mistimed image were exceeded by 130 of the 911 images. With independent errors of 13~ms standard deviation on all images, the estimates follow the injected errors with a correlation of 0.92 on G22, and correcting the tags leaves 3.8 of the 11.9~ms (robust standard deviation); on F1 the correlation is 0.70. With the thinned tie points that Pix4D exports, the check thus finds the time-tag error of a single image from about 15~ms on the flat block and from 30--40~ms over relief. Sound but poorly connected images can stand out as well (4 of 405 beyond 15~ms on G22, 24 of 911 beyond 30~ms on F6), but the correction hardly lowers their reprojection error (4.7 to 4.5~px for the largest on G22), whereas it brings a mistimed image back to a normal value (2.9 to 1.5~px); an image is therefore flagged only if both its estimate stands out and the correction lowers its reprojection error clearly.

\subsection{Clock bridge}
\begin{figure}[htbp]
\centering
\includegraphics[width=\linewidth]{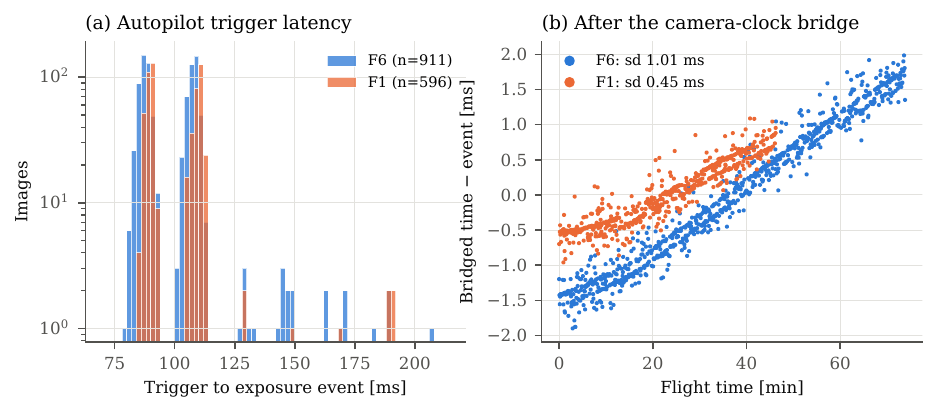}
\caption{(a) Latency between the autopilot trigger and the camera's exposure event (logarithmic counts): two modes 20~ms apart and a sparse tail to about 200~ms on both flights. (b) Time from the camera-clock bridge minus the exposure event, after removing the common constant.}
\label{fig:latency}
\end{figure}

\begin{table}[htbp]
\centering\small
\setlength{\tabcolsep}{4pt}
\begin{tabular}{p{0.36\linewidth}rrrr}
\toprule
 & F6 & F1 & H3 & J23 \\
\midrule
Images / triggers without image & 911 / 74 & 596 / 22 & 968 / 3 & 694 / 2 \\
Common latency of the bridge [ms] & $+97.1$ & $+99.3$ & $+103.6$ & $+92.9$ \\
Per-image error after the bridge, sd [ms] & 1.01 & 0.45 & 0.20 & 3.38 \\
\bottomrule
\end{tabular}
\caption{Clock bridge against the repaired electrical events (used for validation only), after removing the common latency. The standard deviations describe relative image timing against the repaired events, conditional on removing that common offset. The repair itself was checked on held-out intact pulse widths; Hornet has no intact falling edge, and its pulse width is taken from the other flights.}
\label{tab:bridge}
\end{table}
Trigger times alone carry 13--14~ms of per-image scatter (about 22~cm along track) on F6 and F1, with two latency modes 20~ms apart and a sparse tail to 200~ms. The modes are one period of the 50~Hz main loop of the autopilot apart and the tail lies two to six periods above the lower mode, so this jitter is made in the autopilot: the trigger entry of the log is written at a fixed point of the loop, and the exposure follows it by 88--90~ms plus a whole number of loop periods. The camera clock removes it (Fig.~\ref{fig:latency}, Table~\ref{tab:bridge}). On F6, F1 and J23 the remaining error is dominated by a linear trend over the flight, not by noise (about 3~ms over 73~minutes on F6). On three flights the error stays within 1~ms (standard deviation). On J23 the trend is 17~ms/h, that is 11.6~ms over the 41~minutes of the flight; after removing a linear term the standard deviation is 0.26~ms. Evaluated later in the same way, G22 and S19 have a common latency of 102.8 and 89.9~ms and trends of 12 and 28~ms/h (standard deviations of 2.1 and 0.8~ms, and of 0.17 and 0.21~ms without the trend). Slow, roughly linear variations of the delay between trigger and exposure signal of this camera, of up to 2.4~ms, have been reported by \citet{gnssstereo2025}; whether the trend here comes from the camera or from the time map of the autopilot is not known. A bridge with a constant latency is therefore not sufficient in general.

\subsection{Latency from the imagery and the interior orientation}\label{sec:latency}
The coarse stage recovers $+92.4$~ms on F6 against the event reference of $+97.1$~ms. The fine stage converges to the same value from starting points up to $\pm$1~s away. Table~\ref{tab:latency} lists its results on four flights, with the event times as time tags so that the true offset is zero; with the bridged times the offsets are $-5.35$, $-2.52$, $-3.05$ and $+5.05$~ms, so they do not come from the clock bridge.
\begin{table}[htbp]
\centering\small
\setlength{\tabcolsep}{4pt}
\begin{tabular}{p{0.44\linewidth}rrrr}
\toprule
 & F6 & F1 & J23 & H3 \\
\midrule
Free interior orientation: $\hat\tau$ [ms] & $-5.35$ & $-2.48$ & $-2.88$ & $+5.08$ \\
\quad formal $\sigma_\tau$ [ms] & 0.12 & 0.12 & 0.15 & 0.16 \\
\quad corr$(\tau,c_y)$ & $+0.75$ & $+0.46$ & $+0.84$ & $-0.94$ \\
\quad $c_y$ minus event-timed block [px] & $-1.66$ & $-1.19$ & $-0.96$ & $-1.34$ \\
Sensitivity to the forward lever arm [ms/m] & $-57$ & $-59$ & $-54$ & $-51$ \\
Forward lever arm set to zero: $\hat\tau$ [ms] & $+0.23$ & $+3.27$ & $+2.39$ & $+1.00$ \\
$c_y$ held: $\hat\tau$ [ms] & $-1.78$ & & $-0.82$ & $+1.82$ \\
Interior orientation held (own block): $\hat\tau$ [ms] & $+0.03$ & & $-0.01$ & $+0.87$ \\
Interior orientation of another flight: $\hat\tau$ [ms] & $-0.79$ & $+0.90$ & & $+3.17$ \\
\quad taken from & F1 & F6 & & F6 \\
\bottomrule
\end{tabular}
\caption{Time offset estimated by the self-calibrating adjustment with event-timed images; $\tau$ is the exposure epoch minus the time tag, and the true value is zero only by construction of the electrical reference. On all four flights the time tags are the falling edge of the EXPOSURE pulse plus half the exposure time. G22 and Hornet, not in this table, carry an additional $-1.75$~ms (Section~\ref{sec:discussion}). Absolute values must be compared on one convention: on the uncorrected convention the $-0.7$~ms of G22 in Section~\ref{sec:latency} becomes $-2.45$~ms. Paired differences within one flight do not depend on the choice. ``Held'' values come from the event-timed Pix4D block of the same or of another flight.}
\label{tab:latency}
\end{table}

With a free interior orientation the estimate differs from the event reference by $-5.3$ to $+5.1$~ms, 19 to 46 times the formal precision. The formal precision is not a useful measure of these estimates. Leaving out one of six groups of consecutive flight lines of F6 gives estimates between $-6.1$ and $-4.3$~ms. Every deletion removes observations from one fixed sample of 196\,929 tie points, and points left with fewer than three rays are dropped, which costs a further 0.3 to 1.0\% of the observations. The jackknife standard deviation is 1.6~ms with the equal-group formula. With the delete-$m_j$ form for the unequal groups of 103 to 214 images \citep{busing1999} it is 1.7~ms, fourteen times the formal value. All seven adjustments reached the cap of 30 iterations (final scaled gradient $5$--$6\times10^{-3}$); $\tau$ settles to 0.01~ms within ten iterations (see below). The jackknife measures sensitivity to the choice of lines; it cannot reveal a bias shared by all lines. For $c_y$ and $c_x$ of the same adjustments the jackknife gives 0.56 and 0.22~px. Two initial blocks of F6 differ by 0.8~ms and two tie-point subsets of one block by 1.1~ms. Against 1.6 to 1.7~ms the offset of F6 is about three standard deviations.

\begin{figure}[htbp]
\centering
\includegraphics[width=0.55\linewidth]{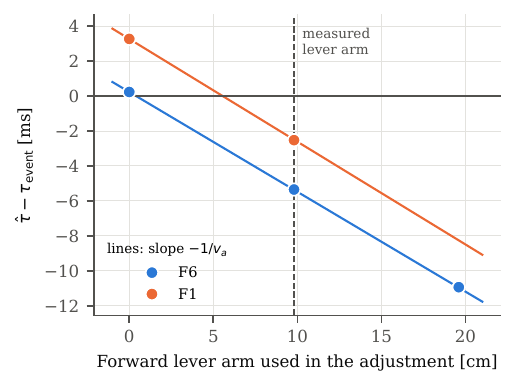}
\caption{Time offset estimated by the self-calibrating adjustment minus the event reference, as a function of the forward lever arm assumed in the adjustment. The lines have the slope $-1/v_a$ predicted by Remark~\ref{rem:lever}.}
\label{fig:lever}
\end{figure}

\textbf{Three exchangeable explanations.} An error of the time reference, an error of the forward lever arm and a shift of the principal point all displace the camera along the airframe axis (Remark~\ref{rem:lever}). Moving the lever arm in the adjustment confirms the predicted sensitivity, $-51$ to $-59$~ms/m against $-1/v_a$ (Fig.~\ref{fig:lever}). The four flights show the following pattern. The sign of the offset follows the mounting: negative on the first airframe, positive on the second. In every block the adjustment with free $\tau$ moves $c_y$ in the same image direction against the event-timed block, by $-1.0$ to $-1.7$~px, on both airframes and with both lenses; because the camera is rotated by 180$^\circ$ on one airframe relative to the other, the same image shift corresponds to opposite signs of $\tau$, and corr$(\tau,c_y)$ changes sign accordingly. Since the forward lever arm has the same sign in camera axes on both airframes (Section~\ref{sec:demo}), the same pattern is equally described as a displacement of 6 to 8~cm along the camera axis in the direction that shortens the lever arm: with the forward lever arm set to zero the offsets are $+0.2$, $+3.3$, $+2.4$ and $+1.0$~ms, all of one sign and within the empirical scatter of each other (Table~\ref{tab:latency}). A lever-arm error of this size contradicts the stated uncertainty of 2--3~mm, but the lever arms were not measured independently for this study.

\textbf{Holding the interior orientation.} With $c_y$ held at the value of the event-timed block the offsets drop to $-1.8$, $-0.8$ and $+1.8$~ms, and with the whole interior orientation held to $+0.03$, $-0.01$ and $+0.87$~ms, while the a~posteriori standard deviation of unit weight changes by 0.04 to 0.14\%. As a control, the same adjustment with $\tau$ held at the event time and a free interior orientation reproduces the principal point of the commercial software within 0.35~px on F6 ($c_y$ within 0.26~px), so the shift of $c_y$ is not a difference between the two implementations; freeing $\tau$ lowers the standard deviation of unit weight by 0.04\%. The imagery therefore holds only a weak preference between solutions that differ by several milliseconds. Holding the interior orientation of the event-timed block returns the event reference; this shows that the two adjustments are consistent, not that the reference is right, because the event-timed self-calibration has already absorbed any camera-fixed displacement into its principal point. The same holds for an interior orientation taken from another flight. F1 with the interior orientation of F6 gives $+0.90\pm0.09$~ms and F6 with that of F1 gives $-0.79\pm0.06$~ms (formal precision; one pair of flights, flown on consecutive days without touching the camera, seen from both sides). H3, flown eleven weeks earlier with the same camera body and lens on the other airframe, gives $+3.17\pm0.06$~ms with the interior orientation of F6 (free $+5.08$, own $+0.87$~ms) and a 1.5\% larger standard deviation of unit weight (0.940 against 0.926).

\begin{table}[htbp]
\centering\footnotesize
\setlength{\tabcolsep}{4pt}
\begin{tabular}{llrrrl}
\toprule
Flight & Date & $c_x$ [px] & $c_y$ [px] & $f$ [mm] & Since the previous flight \\
\midrule
H3 & 9 Feb & 4756.5 & 3180.4 & 23.069 & \\
G22 & 22 Apr & 4757.6 & 3173.7 & 23.068 & lens refitted; other airframe \\
F6 & 27 Apr & 4749.2 & 3177.7 & 23.069 & camera taken out, lens on \\
F1 & 28 Apr & 4750.5 & 3177.0 & 23.065 & not touched \\
\bottomrule
\end{tabular}
\caption{Self-calibrated principal point and focal length of the same camera body and 24~mm lens in the event-timed blocks of four flights. The time tags of G22 are 1.75~ms earlier than in the other flights (Section~\ref{sec:discussion}), which accounts for $-0.7$~px in $c_y$.}
\label{tab:pp}
\end{table}
\textbf{Stability of the principal point.} Table~\ref{tab:pp} lists the self-calibrated values of the same camera and lens. The focal length repeats within 0.004~mm over eleven weeks, two airframes and two sites; on flat terrain the focal length follows the camera heights (Section~\ref{sec:vertical}), so this agreement presupposes correct trajectories. The principal point repeats within 1.3~px between the two flights on consecutive days. It differs by 8.4~px in $c_x$ and 4.0~px in $c_y$ (31 and 15~\textmu m on the sensor; 3.3~px in $c_y$ after allowing for the time-tag convention) between G22 and F6, between which the camera was taken out of the airframe with the lens attached, and by 7.3 and 2.7~px between H3 and F6. The change in $c_x$ cannot be a timing or lever effect, because it is across the flight direction and would correspond to 33~cm at the flying height. It can be a movement of the lens relative to the sensor \citep{riekezapp2009}, or a different separation of principal point, camera tilt and tangential distortion in blocks of different geometry (G22 is a grid at 246~m, F6 has north--south lines at 303~m); the pattern does not follow the handling record simply, since $c_x$ agrees within 1.1~px between H3 and G22, between which the lens was refitted. One pixel in $c_y$ corresponds to 2.4 to 3.1~ms of time offset at the flying heights and speeds of these flights, so a transferred interior orientation ties the time offset to the reference of the source flight only as far as the principal point repeats. Within one flight it repeats much better: the east--west and the north--south lines of G22, processed as two blocks without a common image, give $c_x=4757.7$ and 4757.1~px, $c_y=3173.9$ and 3173.5~px and focal lengths that differ by 0.009\% (the full grid: 4757.6, 3173.7~px). The difference of 0.5~px in $c_y$ corresponds to 1.2~ms. The mean checkpoint positions of the two blocks differ by $2.1\pm2.5$~cm east, $3.6\pm1.3$~cm north and $2.5\pm2.5$~cm in height.

\textbf{Independent indications.} Two analyses bear on which side carries the difference. First, a time-tag error leaves a pattern in the camera-position residuals that a constant error of the forward lever arm does not. The lever arm is fixed in the camera frame at any attitude and is taken by the principal point. A lever-arm error combined with varying attitude also leaves residuals, but this case has not been tested with a control run; the velocity is not fixed in the camera frame, because pitch variations, vertical air motion and speed changes turn and stretch it from image to image (Remark~\ref{prop:info}, item 6). The injected-error runs give this pattern empirically: the residual of each camera (adjusted minus input position) is linear in $\delta$, and its slope is the response of the block to a time-tag error after the principal point and the map have taken their part. The response is largest in height (standard deviation 4.6~cm per 50~ms on F6 and 6.2~cm on G22, against 0.7 and 1.2~cm along track). Projecting the residuals of the unshifted block on the response estimates the error of its time tags; this is the position of the minimum of the residual variance over $\delta$. The estimate uses the same cameras, geotags and bundle as the template. On G22, with runs at 0 and $+50$~ms only, the template is the difference of the two residual fields, so it contains the negative of the baseline residual, which enters the numerator again. The zero crossing is therefore a minimum of a residual norm. Reading it as an absolute timing error assumes that the nuisance residuals are uncorrelated with the template. It gives $-4.1\pm1.6$~ms for F6 (bootstrap over 38 flight lines; $-3.8\pm2.2$~ms from the along-track, $-4.3\pm1.7$~ms from the vertical and $+1.3\pm3.3$~ms from the cross-track component) and $-0.7\pm1.2$~ms for G22, both referred to the time tags of Section~\ref{sec:methods}. The bootstrap error understates the uncertainty. The east--west lines of G22, processed as a block of their own, give $-3.6\pm1.1$~ms, whereas the same 405 images evaluated within the full grid give $-1.6\pm1.3$~ms; the north--south lines give $-3.0\pm1.2$~ms as a block of their own and $-1.6\pm1.7$~ms within the grid. The composition of the block alone changes the estimate by 1.5 to 2~ms, so each of these values is uncertain by about 2~ms beyond its quoted error. A regression restricted to the along-track velocity deviations within the flight lines is much weaker, since the position priors leave only 5 to 9\% of such an error in the residuals: $-2.6\pm5.2$~ms on F6 and $-2.6\pm4.4$~ms on G22. On the loosely georeferenced block of F1, whose camera centres are determined by the images alone, the regression on the velocity deviations gives $-2.8\pm1.3$~ms. The self-calibrated estimates are $-5.3$~ms (F6) and $-2.5$~ms (F1). These analyses use the same images and trajectories as the self-calibration and share its noise, but they involve neither the lever arm nor the principal point. They indicate exposures 1 to 4~ms earlier than the time tags on the first airframe, of which about 1.3~ms are expected from the shutter (Section~\ref{sec:discussion}); they do not give one common value, and with an uncertainty of about 2~ms they are not precise enough to decide how the self-calibrated offsets divide between time and lever arm. Second, the estimate is sensitive to image-model terms far below what the self-calibration resolves. Pre-correcting the image coordinates of F6 for a scale difference $a$ between the row direction and the column direction, the form of an affinity and of the effect of a focal-plane shutter (expected magnitude $2\times10^{-4}$), changes $\hat\tau$ by 1.8~ms per $10^{-4}$; the cost is lowest near $a=-1.3\times10^{-4}$, where $\hat\tau=-3.0$~ms.

In summary, the self-calibrated time offset and the electrical event disagree by 2.5 to 5.3~ms on four flights, with a sign that follows the camera mounting. The disagreement cannot be assigned to the estimate, the reference, the lever arm or the image model with the present data; what is established is that the formal precision understates the uncertainty by an order of magnitude.

With the event records withheld from the whole estimation path (images and their time stamps only, the block itself processed with bridged times at 10~m position accuracy, events joined after the estimate for scoring), the fine stage on F6 gives $+90.99\pm0.12$~ms, i.e.\ $-6.15$~ms from the event reference, with all 911 images associated; the block oriented with event times gives $-5.35$~ms. On F6 (loose block, 196\,537 points, 1.23~million observations) the adjustment meets its stopping rule after 118 iterations; the latency settles to within 0.01~ms of its final value by iteration 10 and changes by less than 0.1~\textmu s between iterations 30 and 118, so the results after 30 iterations in Table~\ref{tab:latency} are converged in $\tau$. Single-direction subsets are unobservable (Proposition~\ref{prop:translation}); their values are not interpreted.

\subsection{End-to-end accuracy}\label{sec:endtoend}
\begin{figure}[htbp]
\centering
\includegraphics[width=\linewidth]{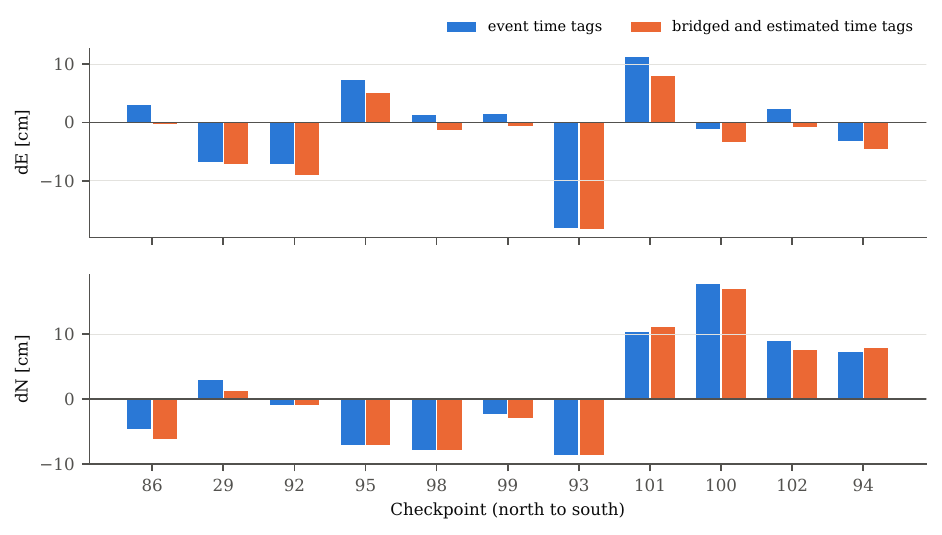}
\caption{Horizontal checkpoint errors on F6 (estimated minus surveyed), event versus bridged and estimated time tags, with identical processing settings; paired differences in Table~\ref{tab:checkpoints}.}
\label{fig:checkpoints}
\end{figure}

\begin{table}[htbp]
\centering\small
\setlength{\tabcolsep}{4pt}\footnotesize
\begin{tabular}{lcccc}
\toprule
F6 ($n=11$) & dE [cm] & dN [cm] & dZ [cm] & RMSE$_h$ [cm] \\
\midrule
Event tags & $-0.9\pm7.9$ & $+1.4\pm8.7$ & $+20.6\pm10.3$ & 11.35 \\
Bridged, estimated tags & $-2.9\pm7.0$ & $+1.0\pm8.7$ & $+20.9\pm9.0$ & 11.09 \\
Paired difference & $-2.03\pm0.32$ & $-0.43\pm0.26$ & $+0.33\pm0.87$ & \\
\bottomrule
\end{tabular}
\caption{Mean $\pm$ standard deviation of estimated minus surveyed checkpoint coordinates; for the paired difference (bridged minus event, same points), mean $\pm$ standard error. Pix4D moved the principal point by $-1.70$~px, as Proposition~\ref{prop:pp} predicts for the residual latency offset.}
\label{tab:checkpoints}
\end{table}
For F6 the complete procedure without exposure feedback (bridged time tags, latency from the fine stage with free interior orientation) was carried through to the final block (Table~\ref{tab:checkpoints}, Fig.~\ref{fig:checkpoints}). The two products differ by a coherent translation: the paired east difference is $-2.03$~cm (95\% interval $-2.76$ to $-1.31$~cm, assuming independent checkpoints, which spatial correlation may make optimistic), the north difference is insignificant, and the horizontal RMS displacement between the products is 2.46~cm. The latency used for this block (91.78~ms) is the fine-stage estimate on the block oriented with event times, 5.35~ms earlier than the event reference; the estimate of the fully event-free path is 0.8~ms smaller, which by extrapolation would add 0.3~cm. A final map from the fully event-free path has not been produced. Scaled with the response to the injected errors of Section~\ref{sec:curve} (0.33~cm/ms east, 0.09~cm/ms north; same block and checkpoints, so this shows linearity down to 5~ms and is not an independent test), 5.35~ms give $-1.8$~cm east and $-0.5$~cm north, in agreement with the measurement. The difference in latency thus reaches the map as predicted, and at this wind speed it amounts to 2~cm, small against the 11~cm RMSE of either product. The similar RMSE of both products does not by itself establish equivalence.

\subsection{Vertical counterpart}\label{sec:vertical}
Two pairs of blocks that differ only in the camera heights illustrate Remark~\ref{rem:vertical}. On H3 (flat terrain), a second trajectory solution without fixed ambiguities lies 12.3~cm lower on average and drifts by 20~cm over the flight relative to the fixed solution. The self-calibrated focal length absorbs the mean ($-0.037$\%, against $-0.040$\% for a pure change of flying height), whereas the part that varies along the flight passes to the checkpoint heights almost one to one (slope 1.11, correlation 0.94) and doubles their scatter (7.1 against 3.2~cm). On J23 (terrain-following flight over 90~m of relief), replacing the troposphere model of the GNSS processing changes the camera heights by an amount that grows with height (2.4~cm on average, standard deviation 0.5~cm). The focal length does not change ($+0.001$\%), and the checkpoint heights follow the local camera shift (factor 1.10, correlation 0.98), i.e.\ 1.9~cm per 100~m of terrain height. On H3 the same model difference is uniform ($-0.5$~cm at the cameras).

The height offsets of Table~\ref{tab:cpall} have the sign and size of this mechanism but cannot be attributed with the present data. The three Eger blocks with the 24~mm lens lie 0.06 to 0.09\% of the flying height above the survey (14.8~cm at 246~m, 20.6~cm at 303~m), the block with the 21~mm lens 0.035\%, and H3, on another site and survey, 0.02--0.03\%. A relative focal-length error of this size would produce them, since in a block georeferenced by camera positions alone the object heights scale with the focal length, which the adjustment determines only through relief, tilt and camera-height variation \citep{forlani2018,przybilla2020,stroner2021}. A height datum error of the survey would instead be constant, and with the present flights (one flying height per site and lens) the two are not separated. Timing is not the cause: a time-tag error of 50~ms changes the mean checkpoint height by 3~cm at most on F6 and by 8.6~cm on G22 (Table~\ref{tab:curve}).

\section{Discussion}\label{sec:discussion}
\textbf{Scope of the results.} Propositions~\ref{prop:translation}--\ref{prop:wind} hold exactly for the ideal model of Assumptions~\ref{as:lever}--\ref{as:vel} with level terrain and no distortion, for any GNSS-assisted, self-calibrating block of a frame camera that turns with the airframe (Remark~\ref{rem:scope}). Real blocks deviate from the model. The injected-error experiments show that in independent commercial software the map takes 83 to 105\% of the predicted translation at the checkpoints of the Believer pairs processed with one calibration method (89 to 104\% at the tie points) and the principal point 96 to 101\% of its predicted change. The remainder is a common tilt of the images worth a few centimetres and a deformation of the object space.

\textbf{What can and cannot be recovered.} The airframe-fixed part of a time-tag error is absorbed by the principal point on level terrain. With depth variation the absorption has a price. For relief under a nadir camera, the two-term balance $\Lambda$ of Eq.~\eqref{eq:share} describes what the adjustment does; it combines the weight of the camera positions, the number and weight of the image points, the relief and the flying height. A camera pitch lowers the share of the principal point in a similar way but moves the released part into the focal length and the height, not into the camera positions, so the same $\Lambda$ does not tell where the error goes. For a small share of the camera residuals, the regime of the commercial software used here even over terrain heights with a standard deviation of 42~m, the principal point takes the airframe-fixed part. The wind part is then not flagged by the usual quality figures or by internal comparisons of flight lines, including cross flights; in the ideal model it is exactly invisible, while the real runs show a measurable growth of the vertical camera residuals; its size is predicted by Eq.~\eqref{eq:decomp} from the trajectory and the heading, and only ground control reveals it. For $\Lambda\gg1$ the cameras leave their priors instead, the error is visible, and the map takes the mean displacement of the cameras, which is zero for a balanced block flown across the wind and equal to the wind displacement for one flown along it (Eq.~\eqref{eq:mix}). The time offset itself draws information from depth variation and from velocity fluctuations; in the simulations, with this lens model, lens distortion contributed little. A precise-looking estimate is not necessarily accurate: on four flights the self-calibrated offset and the electrical reference disagree by 2.5 to 5.3~ms at a formal precision of 0.12 to 0.16~ms, while leaving out groups of flight lines on F6 moves the estimate by up to 1.1~ms (jackknife standard deviation 1.6 to 1.7~ms; a sensitivity, not a standard error; a shared systematic bias cannot be found by deleting lines). Time offset, forward lever arm and principal point are exchangeable, so the disagreement cannot be assigned without an independent lever arm, an independent interior orientation and an optical time reference. Fixing the interior orientation removes the freedom, but it ties the result to whatever the source block has absorbed.

\textbf{Practical guidance.} (i) Time-tag errors of a few milliseconds are tolerable for mapping when the product $|\vw|\,|\delta|$ stays below the accuracy target: 5~ms in 5~m/s wind give 2.5~cm. (ii) Event records should be checked and repaired rather than trusted; the pulse edge matters (10~ms), and a signal buffer on the exposure line removes the ringing at its source. (iii) Without exposure feedback, the camera clock bridged through the trigger log gives per-image times to about 1~ms when the latency does not drift, and the common latency follows from the imagery to a few milliseconds. (iv) The formal precision of a self-calibrated time offset should not be reported as its uncertainty; leaving out flight lines gives a realistic value. Three runs with the time tags shifted by $\pm50$~ms estimate the common offset to 1--2~ms in any software, and the time tag of each image can be checked against its tie points (Section~\ref{sec:later}). (v) The checkpoint scatter does not indicate timing errors of tens of milliseconds; the camera-position residuals do, but not errors of a few milliseconds; the mean shift against ground control does. How clearly the residuals respond depends on the software: one that holds the camera positions firmly hides the error in the principal point, and the accuracies entered by the user do not tell which regime applies; the change of the self-calibrated principal point between runs with deliberately shifted time tags does. (vi) Flight lines in two directions are needed for the coarse stage, but neither opposite lines nor cross flights at one height resolve the ambiguity with the principal point; two flying heights or a known interior orientation do, as already concluded by \citet{blazquez2012time}, and so does relief. (vii) Holding only the principal point is worse than holding nothing: the image tilts take over its role, and the focal length and the heights pay for it (55~cm per 50~ms in the block examined).

\textbf{Electrical and optical exposure time.} The reference of this study is the falling edge of the camera's EXPOSURE signal; the pulse is about 10~ms long, much longer than the exposure. \citet{gnssstereo2025} report for the same camera model, operated with the mechanical shutter at 1/4000~s, that this edge occurs when the front curtain is fully open, that the curtain traverses the frame in about 3.5~ms, and that the edge repeats against an optical reference with a standard deviation of 0.19~ms; the absolute offset depends on the image row. Our flights used the same shutter mode, so the centre row is exposed about 1.3~ms before the edge at an exposure of 1~ms, and the rows of one image over an interval of 3.5~ms. Our time tags (edge plus half the exposure time) are then late by about 1.75~ms for the image centre; for G22 this value was subtracted. An offset of this size has the sign of the estimates on the first airframe but not their size, and it is common to all flights, so it does not explain the opposite sign on the second airframe. It corresponds to 3~cm along track, to 0.6~px in $c_y$ and to a map translation of about 1~cm in the winds of these flights. The row-dependent exposure time also stretches the image by about 6~cm (1.2~px) along the flight direction; the Brown model has no such term (Section~\ref{sec:latency}).

\textbf{Limitations.} The exposure is treated as one epoch per image. Airspeed and wind are assumed constant per block in the theory; the prediction of Eq.~\eqref{eq:decomp} does not need this assumption, and the response of a block to its residual was obtained numerically (Section~\ref{sec:curve}), not in closed form. The formal $\sigma_\tau$ is valid for the synthetic model only (Section~\ref{sec:numerics}); its empirical counterpart exists for one flight. The injected-error tests of Section~\ref{sec:curve} rest on two flights of one airframe with 11 and 9 checkpoints, the second with a single error value, and their six comparisons share baselines, images and checkpoints. The tests added later (Section~\ref{sec:later}) remove two of these limits and qualify the result: the position-only control reproduced the injection, and of the prediction fixed in advance for F1 the principal point and the tie points (92\%) held, while the preset test of the map shift failed at the nine checkpoints (114\% against an interval of 80 to 110\%). The excess in the lowest part of that block appeared again when the pair was repeated with the calibration method of the other pairs, so that method is not its cause; the cause is not identified. The second airframe contributes one flight with two checkpoints. Eq.~\eqref{eq:decomp} misses the mean checkpoint shift of the Believer pairs processed with one calibration method by up to 17\% and the mean tie-point shift by up to 11\%, and it depends on the heading (1.4~cm per degree on F6). The effects of per-image errors were computed with our adjustment of a synthetic block, not with the commercial software. The synthetic blocks that reproduce the single shifts use one prior weight. It was set from the growth of the camera-position residuals in the commercial software, whose internal weights are not known, and it is confirmed by the fit of the single checkpoint shifts and by the heights on the two half-blocks of G22 only; the settings scan has not been run for the full grid and for F6. The height response depends on the weights; on F6 the synthetic block is 5~cm off, and only the adjustment of the real measurements reproduces it. The adjustment of the real measurements reproduces the full grid less closely than the other blocks (1.6 and 1.0~cm for single checkpoints, one of them 4~cm off). The object points of the synthetic blocks come from the photogrammetric solution, and a prediction made before any processing would in addition need a terrain model and a heading good to a few tenths of a degree. Eq.~\eqref{eq:share} is a two-term balance; on the real trajectories it holds with two fitted constants per block, and the response with the principal point or the interior orientation held was obtained numerically only. The conclusions on the regime of the software apply to one program in two of its calibration modes; another program, or an adjustment that weights all its matches at their nominal precision, may lie on the visible side and has to be tested. The comparison of principal points rests on four flights of one camera in blocks of different geometry. Lever arms are taken from the airframe documentation and are confounded with the camera mounting. The latency drift on J23 is not modelled. The height offset of the blocks against the survey is not resolved. Six flights over three sites with three airframes and two lenses are analysed, all with one camera model in one integration and all in fixed-wing flight. The event repair refers to the electrical exposure signal; it was checked on intact pulses in flight and on one bench series with a signal buffer, without an oscilloscope or an optical reference.

\textbf{Open items.} The following analyses were not made and would strengthen the results: a linear latency term in the fine stage and its identifiability (J23); the line-group jackknife on F1, J23 and H3; an independent measurement of the forward lever arm to the optical axis on both airframes, with a check of the sign convention of the lever-arm reduction for both camera orientations; an independent principal point from a target-field calibration, repeated after re-seating the camera and the lens, or from a run with planimetric control; the three-run estimate of Section~\ref{sec:later} on H3, where the opposite sign of the self-calibrated offset would make it decisive; injected runs on H3 as the flat-terrain limit; a final block of F6 with the latency of the fully event-free path, an end-to-end run on F1, and a baseline with trigger times plus the mean latency; a run with a few height control points and a re-survey of selected heights for the offsets of Section~\ref{sec:vertical}; one time-tag convention for all flights and an optical test of the EXPOSURE edge at the flight settings; reprocessing of the per-image cases in the commercial software; and a flight with the signal buffer.

\section{Conclusions}
A common time-tag error in a GNSS-assisted, self-calibrating block of a camera fixed to the airframe splits into two parts with different fates. The part along the air-relative velocity is fixed in the camera frame; on level terrain the principal point absorbs it exactly, and it is harmless for the map. The wind part is fixed in the world and translates the object space by $\vw\delta$ without any trace in the residuals. Both follow from an exact invariance of an ideal block, and both can be predicted for a real block from the trajectory and the heading.

Injected errors confirmed the prediction on real data and independent software: 0.33~cm/ms of map translation in east (93\% of the predicted vector with the navigation attitude, 86\% with the image orientations) and 0.32~px/ms of principal-point change (96\%) over $-50$ to $+100$~ms, with a deformation of 5~cm per 50~ms over moderate relief and, for errors of a few milliseconds, no usable indication in the block itself; a cross-grid block in another wind gave 92\% and 100\% at 50~ms, its east--west lines alone 83\% and 100\%, with a map shift across the lines although the mean camera displacement was zero, and its north--south lines alone 105\% and 100\%. In these correlated comparisons the trajectory-only prediction accounted for 83 to 105\% of the mean shifts, with perpendicular errors of at most 2~cm. A map that follows the mean camera displacement would have been wrong by 7 to 34~cm. The tests added later agree with this picture and mark its limits (Section~\ref{sec:later}): a control with shifted positions and unshifted attitudes reproduced the injection; the tie points of seven pairs moved by 89 to 104\% of the prediction; a second airframe with the opposite camera mounting reversed the sign of the principal-point change; and of a prediction fixed in advance over large relief, the principal point and the tie points held while the mean of its nine checkpoints (114\%) fell outside the preset interval. The complete response is a property of the least-squares solution: adjusting a synthetic block built from the trajectory, the image orientations and the terrain reproduced the pattern of the checkpoint shifts in all four blocks, including the deformation. The root-mean-square differences are 0.4 to 1.1~cm horizontally; in height the synthetic F6 block is 5~cm off. With a pitched camera the focal length and the block height respond as well. For relief under a nadir camera, the share between the principal point and the camera-position residuals follows a two-term balance of the weight of the camera positions against the depth information of the image points. A camera pitch lowers the share in a similar way but sends the rest into focal length and height, so this balance is not a general law for real bundles. Where the camera positions are held firmly, as in the software used here, the principal point absorbs the airframe-fixed part even over terrain heights with a standard deviation of 42~m (60~m on F1), and the wind part moves the map without being flagged by the usual quality figures. Where the tie points dominate, or the interior orientation is held, the cameras leave their priors, the error shows, and the map of a block flown across the wind stays largely in place.

The time offset estimated by self-calibration is far less certain than its formal precision. On four flights it differed from the electrical exposure event by $-5.3$ to $+5.1$~ms at a formal precision of 0.12 to 0.16~ms, with a sign that follows the camera orientation on the airframe, and leaving out flight lines gave a jackknife standard deviation of 1.6 to 1.7~ms. Time offset, forward lever arm and principal point are exchangeable along the airframe axis; the present data do not decide which of them, or the reference, carries the difference. The pattern that a time-tag error leaves in the camera-position residuals, which a constant lever-arm error does not produce, indicated exposures $4.1\pm1.6$ and $0.7\pm1.2$~ms earlier than the time tags on two flights of the first airframe. With an interior orientation from another flight of the undisturbed camera the estimate agreed with the event within 1~ms. Three runs with the time tags shifted by $\pm50$~ms, which need no time parameter in the software, gave offsets 1--2~ms smaller than the self-calibration and recovered a hidden error of 20~ms within 1~ms.

For mapping, the consequence is favourable: a difference of 5~ms in the time tags moved the F6 map by 2~cm. A corrupted event record can be repaired to about 0.1~ms (0.07~ms root mean square and 0.20~ms at most in a bench series in which every true edge is known), and without any exposure feedback the autopilot trigger log and the camera clock time-tag the images well enough that the map differs from the event-timed one by a translation of 2.0~cm, which the theory predicts from the wind. Where this is not acceptable, ground control is required to see the wind part; opposite or crossing flight lines at one height are not sufficient.

\section*{CRediT authorship contribution statement}
B\'alint Vanek: Conceptualization, Methodology, Software, Investigation, Data curation, Writing --- original draft, Writing --- review \& editing.

\section*{Declaration of competing interest}
The author is a co-owner of Ventus-Tech, the operator of the flight campaigns and UAV platforms used in this study.

\section*{Acknowledgements}
The author thanks Ventus-Tech (holder of an EASA Light UAS Operator Certificate) for conducting the flight campaigns and providing the UAV platforms.

\section*{Funding}
The author gratefully acknowledges financial support for this research by the Fulbright Visiting Scholar Program, which is sponsored by the U.S. Department of State and the Hungarian-American Fulbright Commission for Educational Exchange. Its contents are solely the responsibility of the author and do not necessarily represent the official views of the Fulbright Program, the Government of the United States, the Government of Hungary, or the Hungarian-American Fulbright Commission for Educational Exchange.
Project no.\ 2026-4.1.1-MISSZI\'OK-2026-00008 has been implemented with the support provided by Ministry of Science and Technology of Hungary from the National Research, Development and Innovation Fund, financed under the 2026-4.1.1-MISSZI\'OK funding scheme.
The funding sources had no involvement in the study design, in the collection, analysis and interpretation of data, in the writing of the report, or in the decision to make it public.

\section*{Data and code availability}
The bundle adjustment of Section~\ref{sec:ba}, with a synthetic cross-wind example, numerical tests, and the scripts for the weight sweep, the reliability numbers, the three-run estimate and the check of single time tags of Section~\ref{sec:later}, is available in the \href{https://github.com/vbnhu/IJPRS_supplement}{software supplement} under the MIT license; these scripts need the exports of the field runs. The exported tie points and camera poses, the checkpoint shifts, the prediction records and the remaining scripts will be deposited in an open repository upon publication of the companion article and are available from the author on request until then. The aerial images are restricted by agreements with the survey clients.

\section*{Declaration of generative AI and AI-assisted technologies in the preparation of this report}
During the preparation of this work, the author used OpenAI Codex, Anthropic Claude Code and Google Gemini in order to check the literature, to write and check the analysis and plotting scripts and the drawing code of Fig.~\ref{fig:concept}, to verify numbers, and to draft and revise text. After using these tools, the author reviewed and edited the content as needed and takes full responsibility for the content of this report.

\bibliographystyle{elsarticle-harv}
\bibliography{references}
\end{document}

%% file: fig_concept.tex
\begin{tikzpicture}[
  font=\scriptsize,
  ar/.style={-{Stealth[length=1.8mm]}, very thick},
  arthin/.style={-{Stealth[length=1.5mm]}, thick},
  lbl/.style={align=center, font=\scriptsize},
  cam/.style={draw=black!80, fill=white, minimum width=0.52cm, minimum height=0.34cm, rounded corners=1pt, thick},
]

\begin{scope}
  \node[font=\footnotesize\bfseries, anchor=west] at (-0.6,4.55) {(a) Camera displacements, plan view};

  \draw[gray!35, line width=4.5pt] (1.15,0.15) -- (1.15,3.95);
  \draw[gray!35, line width=4.5pt] (4.15,0.15) -- (4.15,3.95);
  \node[lbl, gray!75!black] at (1.15,-0.25) {northbound line};
  \node[lbl, gray!75!black] at (4.15,-0.25) {southbound line};

  \draw[ar, orange!85!black] (1.9,3.85) -- (3.35,3.85) node[midway, above, font=\scriptsize\bfseries, orange!80!black] {wind $\mathbf w$};
  \draw[->, thick, gray!75!black] (-0.35,0.35) -- (-0.35,1.15) node[above, lbl] {N};

  \coordinate (c1) at (1.15,1.55);
  \node[cam, rotate=24] at (c1) {};
  \draw[black!80, thick] (c1) -- ++(114:0.25);
  \coordinate (u1) at ($(c1)+(-0.65,1.42)$);
  \coordinate (d1) at ($(c1)+(0,1.42)$);
  \draw[ar, blue!75!black] (c1) -- (u1) node[midway, left, xshift=-1pt, lbl, blue!75!black] {airframe\\part};
  \draw[ar, orange!85!black] (u1) -- (d1) node[midway, above, yshift=1pt, orange!85!black] {$\mathbf w\,\delta$};
  \draw[ar, black!80, densely dashed] (c1) -- (d1) node[midway, right, xshift=1pt, black!80] {$\mathbf d_1$};

  \coordinate (c2) at (4.15,2.45);
  \node[cam, rotate=-24] at (c2) {};
  \draw[black!80, thick] (c2) -- ++(246:0.25);
  \coordinate (u2) at ($(c2)+(-0.65,-1.42)$);
  \coordinate (d2) at ($(c2)+(0,-1.42)$);
  \draw[ar, blue!75!black] (c2) -- (u2) node[midway, left, xshift=-1pt, lbl, blue!75!black] {airframe\\part};
  \draw[ar, orange!85!black] (u2) -- (d2) node[midway, below, yshift=-1pt, orange!85!black] {$\mathbf w\,\delta$};
  \draw[ar, black!80, densely dashed] (c2) -- (d2) node[midway, right, xshift=1pt, black!80] {$\mathbf d_2$};

  \node[black!75, anchor=north west, align=left, text width=5.9cm] at (-0.55,-0.55) {$\mathbf d_1+\mathbf d_2=\mathbf 0$, but both contain the same wind part $\mathbf w\,\delta$.};
\end{scope}

\begin{scope}[xshift=7.5cm]
  \node[font=\footnotesize\bfseries, anchor=west] at (-0.3,4.55) {(b) Airframe part, side view};

  \draw[gray!55, line width=2.2pt] (0.1,0.30) -- (4.6,0.30);
  \coordinate (X) at (2.30,0.30);
  \fill[black] (X) circle (2.2pt);
  \node[anchor=north, yshift=-3pt] at (X) {ground point, unchanged};

  \coordinate (Ct) at (1.20,3.60);
  \coordinate (Cs) at (3.00,3.60);
  \draw[gray!70, thick, fill=white] (Ct) circle (2.4pt);
  \fill[black!85] (Cs) circle (2.4pt);
  \node[gray!70!black, anchor=south east, xshift=3pt, yshift=4pt] at (Ct) {true position};
  \node[black!85, anchor=south west, xshift=-3pt, yshift=4pt] at (Cs) {position at the time tag};
  \draw[ar, blue!75!black] ($(Ct)+(0.12,0.0)$) -- ($(Cs)+(-0.12,0.0)$) node[midway, below, yshift=-1pt, blue!75!black] {$v_a\delta$};

  \draw[gray!70, very thick] (0.60,2.70) -- (1.80,2.70);
  \draw[black!85, very thick] (1.909,2.70) -- (3.109,2.70);
  \node[gray!70!black, anchor=east] at (0.58,2.70) {image};
  \draw[gray!70, densely dotted] (Ct) -- (1.20,2.70);
  \draw[gray!70, thick] (1.20,2.62) -- (1.20,2.78);
  \fill[gray!70] (1.50,2.70) circle (1.5pt);
  \draw[black!60, densely dotted] (Cs) -- (3.00,2.70);
  \draw[gray!70, thick] (2.509,2.62) -- (2.509,2.78);
  \node[gray!70!black, anchor=north, yshift=-1pt] at (2.509,2.62) {$\mathbf c$};
  \draw[blue!75!black, very thick] (3.00,2.58) -- (3.00,2.82);
  \node[blue!75!black, anchor=west, xshift=2pt] at (3.109,2.70) {$\mathbf c+\Delta\mathbf c$};
  \fill[black!85] (2.809,2.70) circle (1.5pt);

  \draw[gray!65, densely dashed] (Ct) -- (X);
  \draw[blue!75!black, thick] (Cs) -- (X);

  \draw[gray!60, <->] (0.20,0.30) -- (0.20,3.60) node[midway, left, font=\scriptsize, gray!75!black] {$H$};

  \node[black!75, anchor=north west, align=left, text width=5.6cm] at (-0.25,-0.55) {With the principal point moved by $\Delta\mathbf c=f\,v_a\delta/H$, the ray of the same image point still meets the ground point.};
\end{scope}

\begin{scope}[xshift=13.9cm]
  \node[font=\footnotesize\bfseries, anchor=west] at (-0.3,4.55) {(c) Wind part, plan view};

  \draw[gray!60, thick, fill=gray!12] (0.20,0.55) rectangle (3.20,3.35);
  \draw[orange!85!black, very thick, densely dashed] (0.90,0.55) rectangle (3.90,3.35);
  \node[gray!70!black, anchor=south west] at (0.15,3.38) {true ground};
  \node[orange!80!black, anchor=north east] at (3.90,0.52) {reconstructed map};

  \foreach \x/\y in {0.75/2.55, 1.85/1.95, 1.05/1.15, 2.45/2.75, 2.35/0.95} {
    \fill[gray!70] (\x,\y) circle (1.6pt);
    \draw[arthin, orange!85!black] (\x+0.07,\y) -- (\x+0.66,\y);
    \fill[orange!85!black] (\x+0.70,\y) circle (1.6pt);
  }
  \draw[ar, orange!85!black] (2.45,3.75) -- (3.15,3.75) node[right, orange!80!black] {$\mathbf w_h\delta$};

  \node[black!75, anchor=north west, align=left, text width=4.6cm] at (0.1,-0.55) {All cameras and all points move alike, so no residual changes.};
\end{scope}
\end{tikzpicture}

%% file: fig_system.tex
\begin{tikzpicture}[
  font=\scriptsize,
  box/.style={draw, rounded corners=2pt, align=center, minimum width=2.25cm, minimum height=0.95cm, fill=white},
  gnss/.style={box, fill=blue!7},
  cam/.style={box, fill=orange!10},
  ap/.style={box, fill=green!8},
  log/.style={draw, align=left, font=\tiny, fill=gray!8, inner sep=2pt},
  sig/.style={-{Stealth[length=1.6mm]}, thick},
  bad/.style={sig, red!75!black, densely dashed},
  lab/.style={font=\tiny, align=center, fill=white, inner sep=1pt},
  panel/.style={font=\small\bfseries, anchor=west}
]
\foreach \col/\name/\title in {0/a/{(a) Healthy}, 1/b/{(b) Corrupted time tags}, 2/c/{(c) Missing camera--GNSS link}} {
  \begin{scope}[xshift=\col*5.35cm]
    \node[panel] at (-0.3,3.55) {\title};
    \node[gnss] (rx\name) at (1.2,2.4) {GNSS receiver\\ZED-F9P\\(raw obs.)};
    \node[ap]   (ap\name) at (3.75,2.4) {Autopilot\\Cube Orange\\(IMU, GNSS time)};
    \node[cam]  (cam\name) at (2.45,0.35) {Camera\\Sony ILX-LR1\\(EXIF clock)};
    \node (ant\name) at (1.2,3.35) {\(\vee\)};
    \draw (ant\name.south) -- (rx\name.north);
    \draw[sig] (ap\name.south) -- node[lab, right, pos=0.55] {trigger} (cam\name.north east);
  \end{scope}
}
\draw[sig, blue!60!black] (cama.north west) -- node[lab, left, pos=0.5] {exposure\\pulse} (rxa.south);
\node[log, below=0.15cm of cama] {UBX TIM-TM2: falling edge = electrical exposure event\\EXIF time, autopilot CAM record};
\draw[sig, red!75!black, decorate, decoration={zigzag, segment length=1.6mm, amplitude=0.5mm, post length=2mm}] (camb.north west) -- (rxb.south);
\node[lab, text=red!75!black] at ($(camb.north west)!0.5!(rxb.south)+(-0.62,0)$) {ringing};
\node[log, below=0.15cm of camb] {only the pulse END survives (falling edge lost);\\pulse width $\approx$10\,ms $\Rightarrow$ 16\,cm along track;\\missed / extra events $\Rightarrow$ images mis-assigned};
\draw[bad] (camc.north west) -- (rxc.south);
\node[red!75!black, font=\large\bfseries] at ($(camc.north west)!0.5!(rxc.south)$) {$\times$};
\node[log, below=0.15cm of camc] {no exposure event;\\timing only from autopilot CAM records\\(latency 88/108\,ms modes) and EXIF clock};
\end{tikzpicture}

%% file: fig_pipeline.tex
\begin{tikzpicture}[
  font=\scriptsize,
  inp/.style={draw, align=center, minimum width=3.3cm, minimum height=0.9cm, fill=gray!10},
  st/.style={draw, rounded corners=2pt, align=center, minimum width=3.3cm, minimum height=0.9cm, fill=blue!6},
  tm/.style={st, fill=orange!12},
  ph/.style={st, fill=green!9},
  prd/.style={draw, rounded corners=7pt, align=center, minimum width=3.3cm, minimum height=0.9cm, fill=yellow!15},
  ar/.style={-{Stealth[length=1.6mm]}, thick},
  lbl/.style={font=\tiny, fill=white, inner sep=1pt, align=center}
]
\node[inp] (cam)  at (0,0)    {Camera events (TIM-TM2)\\EXIF times};
\node[inp] (ap)   at (4.2,0)  {Autopilot log\\IMU, GNSS time, triggers};
\node[inp] (gnss) at (8.4,0)  {GNSS raw: rover F9P,\\base RS2, VRS / CORS};
\node[tm] (tt)   at (4.2,-1.7) {Time tags $t_i$\\(a) falling edge (b) repair\\(c) stage 0: clock bridge};
\node[st] (traj) at (8.4,-1.7) {Trajectory and attitude\\(integer-held FGO)};
\draw[ar] (cam.south) |- (tt.west);
\draw[ar] (ap.south) -- (tt.north);
\draw[ar] (gnss.south) -- (traj.north);
\draw[ar] (ap.east) -- node[lbl, above] {IMU} (6.3,0) -- (6.3,-1.7) -- (traj.west);
\node[st, minimum width=7.5cm] (geo) at (6.3,-3.4) {Camera centres $\mathbf C(t_i)$ = trajectory + attitude $\cdot$ measured lever arm};
\draw[ar] (tt.south) -- (tt.south |- geo.north);
\draw[ar] (traj.south) -- (traj.south |- geo.north);
\node[inp] (img) at (0,-5.1) {Images};
\node[ph] (loose) at (6.3,-5.1) {(c) Pix4D, loose positions\\(10\,m), self-calibrating};
\node[tm] (s1)    at (6.3,-6.8) {Stage 1: latency $\tau$\\by trajectory matching};
\node[tm] (s2)    at (6.3,-8.5) {Stage 2: self-calibrating BA\\with $\tau$ as unknown};
\node[st] (fgeo)  at (6.3,-10.2) {Geotags $\mathbf C(t_i+\hat\tau)$};
\node[ph] (final) at (6.3,-11.9) {Pix4D, geotags 2/3\,cm,\\self-calibrating};
\node[prd] (prod) at (6.3,-13.6) {Orthomosaic, DSM\\horizontal error $\le|\mathbf w|\,|\delta|$};
\draw[ar] (geo.south) -- (loose.north);
\draw[ar] (loose) -- node[lbl, right=2pt] {camera centres} (s1);
\draw[ar] (s1) -- node[lbl, right=2pt] {$\tau_1$} (s2);
\draw[ar] (s2) -- node[lbl, right=2pt] {$\hat\tau$} (fgeo);
\draw[ar] (fgeo) -- (final);
\draw[ar] (final) -- (prod);
\draw[ar] (loose.east) -- (8.6,-5.1) -- node[lbl, right] {tie\\points} (8.6,-8.5) -- (s2.east);
\draw[ar] (geo.east) -- (10.7,-3.4) -- node[lbl, right] {(a), (b):\\$\tau$ known} (10.7,-10.2) -- (fgeo.east);
\draw[ar] (img.east) -- (loose.west);
\draw[ar] (img.south) -- (0,-11.9) -- (final.west);
\end{tikzpicture}